\documentclass[11pt]{article}
\usepackage[preprint]{acl}
\usepackage{times}
\usepackage{latexsym}
\usepackage[T1]{fontenc}
\usepackage[utf8]{inputenc}
\usepackage{microtype}
\usepackage{inconsolata}
\usepackage{graphicx}
\usepackage{booktabs}
\usepackage{multirow}
\usepackage{amsmath}
\usepackage{amssymb}
\usepackage{amsthm}
\usepackage{listings}
\usepackage{tcolorbox}
\newtcolorbox{takeawaybox}{
  colback=gray!12,
  colframe=gray!45,
  boxrule=0.5pt,
  arc=3mm,
  left=8pt, right=8pt, top=4pt, bottom=4pt,
  before skip=5pt, after skip=5pt
}
\newtheorem{proposition}{Proposition}
\newtheorem{lemma}{Lemma}
\newtheorem{corollary}{Corollary}

\title{Tikhonov Adapters: Backpropagation-Free Adaptation of Large Language Models via Self-Distillation}
\author{
  Yuan Peiwen$^{1}$ \quad Zhu Changsheng$^{1,\ast}$ \quad Yuyi Wang$^{2,\ast}$ \\
  {\normalfont $^{1}$Lanzhou University of Technology} \\
  {\normalfont $^{2}$CRRC Zhuzhou Institute, China}
}

\begin{document}
\maketitle
\begingroup
\renewcommand{\thefootnote}{\fnsymbol{footnote}}
\footnotetext[1]{Corresponding authors.}
\endgroup

\begin{abstract}
Backpropagation makes language model adaptation far costlier than inference in memory and data. Yet many tasks admit self-distillation, where two forward passes of a frozen model yield hidden-state supervision. We propose Tikhonov adapters,
lightweight layer-wise residual branches solved in closed form
from forward passes alone. Without backpropagation, a single
solver applies to any adaptation task expressed as hidden-state
differences and keeps memory close to inference.
Test performance tracks the spectral coverage of student states rather than raw token count.
In context internalization, our adapters run fastest, cut peak memory by up to 63\%, and outperform gradient-based baselines on most benchmarks.
In speculative decoding, Tikhonov adapters bridge training-free probes and trained drafters.
Our drafter outperforms training-free baselines, uses up to $3.4\times$ less memory and $5.6\times$ less time than gradient descent.
\end{abstract}

\section{Introduction}

Adapting a large language model still defaults to backpropagation. Caching activations and optimizer states inflates memory far beyond inference. Iterative fine-tuning also needs substantial data to converge, creating a steep barrier for users with limited compute and data. Can we adapt a frozen model using forward passes alone?

Many adaptation tasks fit self-distillation, where a frozen model sees extra information during adaptation that is absent at inference. The two forward passes share one representation space, so their aligned hidden-state differences give regression targets. Representation-aligned distillation uses hidden-state regression, but still relies on gradient descent~\citep{muralidharan2024minitron,he2026red}. Activation steering avoids backpropagation by adding fixed directions to hidden states, which later nonlinear layers amplify~\citep{turner2023activation,li2023iti}. Because this shift is constant across inputs, it mainly nudges coarse traits and cannot handle general input-dependent adaptation. Inspired by both, we model each sub-module difference as an input-dependent linear residual with a closed-form solution.

\begin{figure}[t]
    \centering
    \includegraphics[width=0.86\columnwidth]{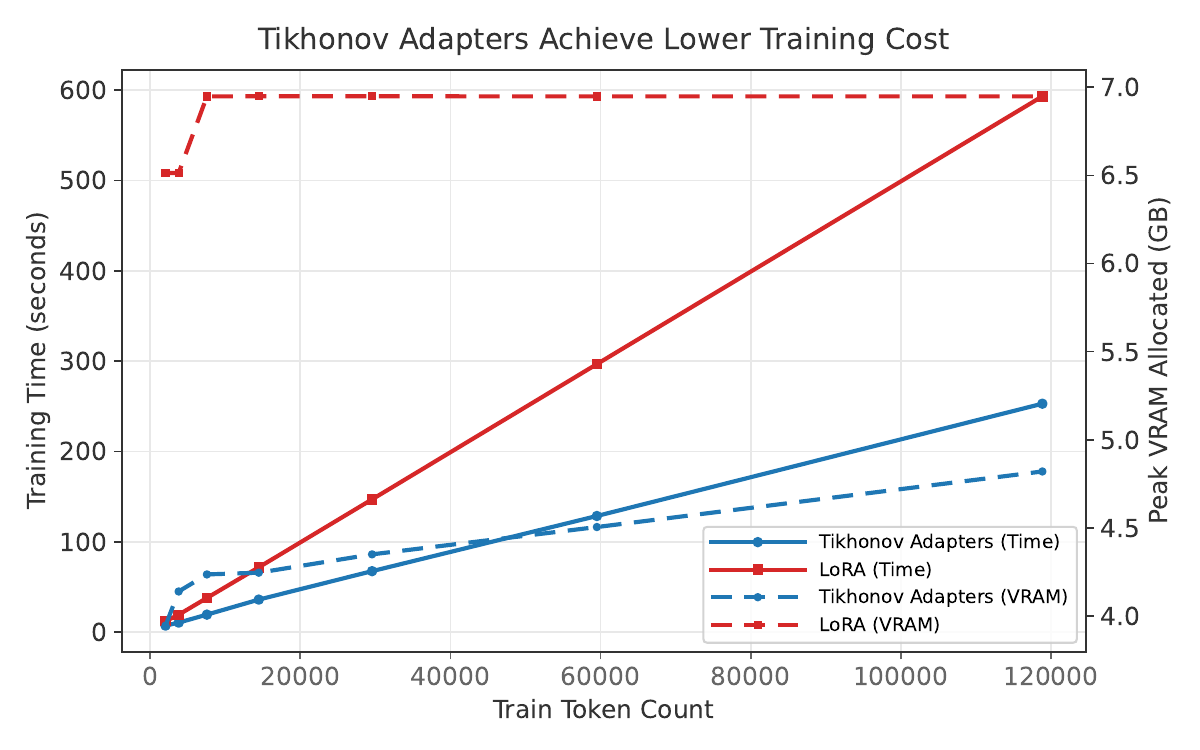}
    \caption{Adaptation time (solid) and peak allocated memory (dashed) on Qwen3-1.7B, comparing Tikhonov adapters against LoRA.}
    \label{fig:cost_comparison}
\end{figure}

We propose Tikhonov adapters, lightweight branches solved sequentially one layer at a time. Each layer uses streaming forward statistics in closed form, avoiding backpropagation and keeping memory close to inference (Figure~\ref{fig:cost_comparison}). Enabling each layer before fitting the next lets deeper layers account for upstream attention shifts. To show generality across temporary and reusable settings, we test two illustrative tasks by attaching branches to attention layers. In context internalization, prior methods pre-train compressors~\citep{ge2024incontext} or fine-tune adapters with gradients~\citep{wang2024templora}. We instead encode a passage from paired forward passes alone. In speculative decoding, trained drafters require heavy training~\citep{li2024eagle}, while training-free probes use raw backbone alignment~\citep{goel2026esp}. We bridge both by solving a reusable drafter in minutes.

Our contributions are three-fold:
\begin{itemize}
    \item We propose Tikhonov adapters, a backpropagation-free framework for tasks where a frozen model supplies its own supervision. Using closed-form solving and streaming accumulation, our solver keeps peak adaptation memory close to inference.
    \item We characterize the residual a linear adapter can
    predict, derive conditions for reducing final representation
    error and bound the excess log loss on teacher answers.
	\item We show how the spectral coverage of student states
    relates to test performance. This yields a rule of thumb
    for setting the training budget from the hidden size
    of the model.
\end{itemize}

\section{Related Work}

\paragraph{Context compression.}
Prompt pruning~\citep{jiang2023llmlingua,li2023selective} and cache compression~\citep{devoto2025kvcache,li2024longrange} discard tokens or states, risking information loss. Learned compressors map passages to shorter vectors~\citep{ge2024incontext,chevalier2023autocompressors,mu2023gist}, compact prompts~\citep{wingate2022contrastive,deng2025gist}, or merged tokens~\citep{tang2026seco,li2026ztokens}, relying on gradient training over large corpora. We instead adapt to a passage in closed form without backpropagation or large-scale training.

\paragraph{Adapting to a single context.}
Test-time learning updates parameters on the input or on
retrieved examples~\citep{hu2025tlm,fang2025reusingpd,hubter2024sift}.
Temp-LoRA and StreamAdapter fit temporary weights to the
context~\citep{wang2024templora,muhtar2024streamadapter}.
InfiniteICL writes information into model parameters~\citep{cao2025infiniteicl},
and latent context compilation learns adapters and buffer tokens by
distillation~\citep{li2026latentcontext}. Rather than inheriting the memory and convergence overhead of
iterative gradient descent, we solve the adapter weights
analytically from paired forward passes.

\paragraph{Learning from hidden states.}
Steering methods add fixed directions to activations to nudge global traits~\citep{turner2023activation,li2023iti,zou2024repeng}. Our adapter instead predicts an input-dependent residual for each token. Distillation methods match intermediate representations~\citep{muralidharan2024minitron,hao2025lrc,he2026red} or align embedding trajectories~\citep{hu2026elf} through end-to-end gradient descent. We instead avoid gradient descent and solve each layer in closed form.

\paragraph{Speculative decoding.}
Speculative decoding verifies multiple draft tokens in parallel while preserving the target distribution~\citep{leviathan2023speculative,chen2023speculative}. Medusa, EAGLE, and multi-token prediction train dedicated drafters~\citep{cai2024medusa,li2024eagle,gloeckle2024mtp}. Training-free methods use parallel tokens~\citep{monea2023pass}, $n$-gram drafting~\citep{fu2024lookahead}, or mask probing~\citep{goel2026esp} over future-token signals in hidden states~\citep{pal2023futurelens}. Our approach sits between training-free probing and full
drafter training. It uses only forward passes on self-generated
text, yet solves a reusable drafter in closed form within minutes.

\paragraph{Concurrent work.}
In-Context Compilation~\citep{merzin2026icc} also applies closed-form Tikhonov updates to attention differences, focusing on few-shot in-context learning. It caches only the final prompt token, overwrites sparse projection rows, and solves all layers in one pass from unadapted states. We instead keep weights frozen with low-rank adapters and process all aligned tokens in fixed $O(d^2)$ streaming memory. Layer-wise sequential solving accounts for upstream shifts, avoiding redundant updates and limiting error propagation. In addition to empirical evaluation, we derive error and generation-loss bounds and extend the approach beyond context internalization.

\begin{figure*}[t]
    \centering
    \includegraphics[width=0.90\textwidth]{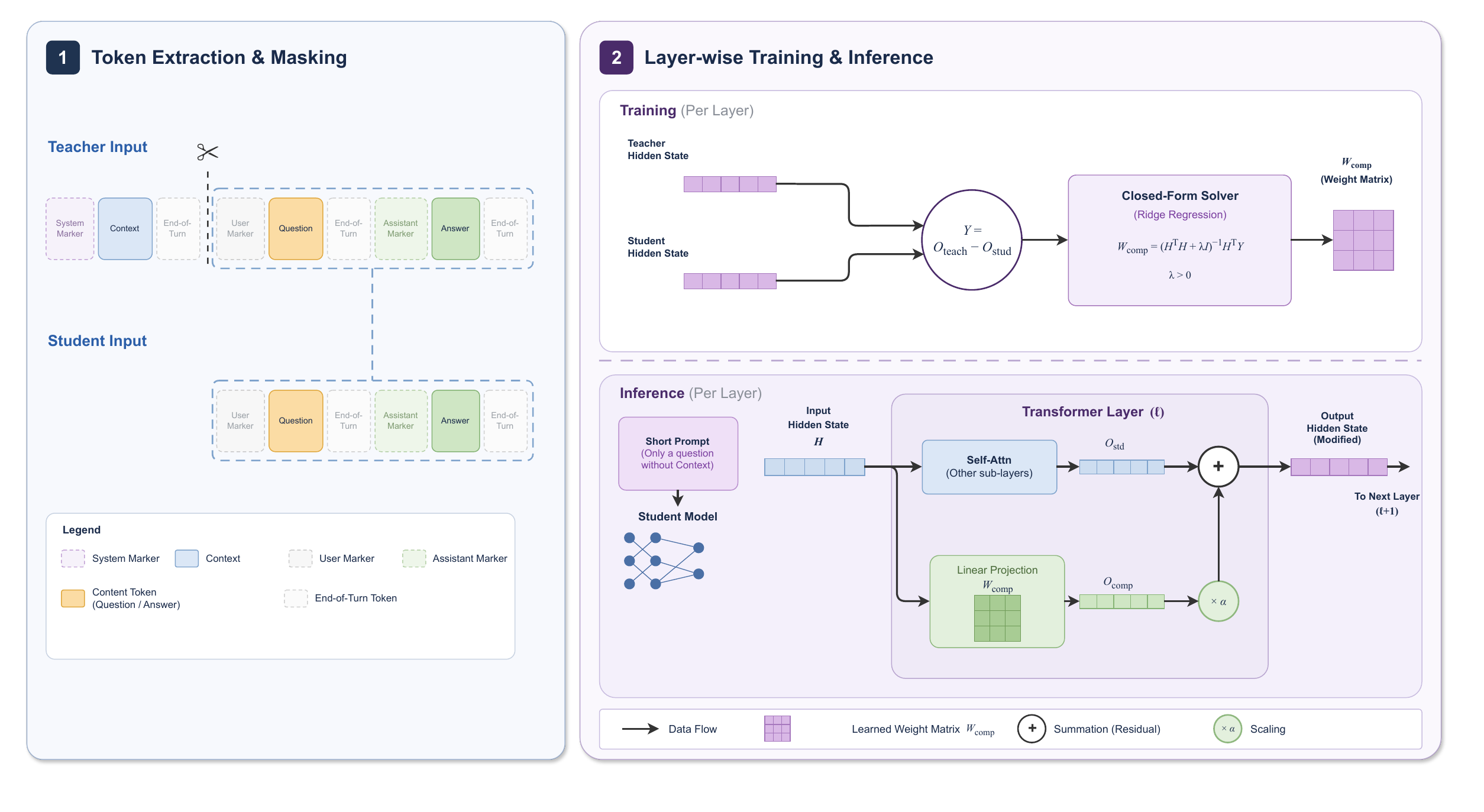}
    \caption{Tikhonov adapters applied to context internalization. We align the shared question and answer tokens across teacher and student passes of the frozen model and solve a closed-form branch for each layer's attention residual. At inference, the fitted branches let the student answer without the passage.}
    \label{fig:solver}
\end{figure*}

\section{Tikhonov Adapters}

\subsection{A shared layer-wise solver}
\label{sec:solver}

Our framework applies whenever an $L$-layer frozen transformer of hidden size $d$
can run in two configurations. The teacher receives information
available during adaptation, while the student receives only the input
available at deployment. Each instantiation is determined by this
single choice.
At layer $l$ and position $t$, let $\mathbf o_t$ be the student's
attention output before residual addition. The adapter changes it to
\[
 \tilde{\mathbf o}_t=\mathbf o_t+
       m_t\alpha_l\mathbf W_{\text{comp}}\mathbf x_t 
\]
where $\mathbf W_{\text{comp}} \in \mathbb R^{d\times d}$ is the adapter matrix. The mask $m_t\in\{0,1\}$ selects active positions and
$0<\alpha_l\le1$ scales the adapter output. Each application
specifies the conditioning state $\mathbf x_t\in\mathbb R^d$ and
which positions share a matrix.

For each of $N$ aligned positions, we pair the student feature
$\mathbf x_i$ with the target
$\mathbf y_i=\mathbf o_{\text{teach},i}-\mathbf o_{\text{stud},i}$.
The current adapter is off when we record the student output.
Stacking the pairs as columns of $\mathbf H,\mathbf Y\in\mathbb R^{d\times N}$
gives the Tikhonov objective
\[
 \min_{\mathbf W}\ \|\mathbf W\mathbf H-\mathbf Y\|_F^2+
             \lambda\|\mathbf W\|_F^2,
\]
where $\lambda>0$ is the regularization weight. The unrestricted
solution is $\mathbf R(\mathbf M+\lambda\mathbf I)^{-1}$, where
$\mathbf M=\mathbf H\mathbf H^\top$ and
$\mathbf R=\mathbf Y\mathbf H^\top$.

\paragraph{Streaming accumulation.}
Materializing $\mathbf H$ and $\mathbf Y$ in full requires
$O(dN)$ memory that grows linearly with the total number of
training tokens $N$. To avoid this overhead, we accumulate
the two $d \times d$ sufficient statistics incrementally as
tokens arrive, $\mathbf M \leftarrow \mathbf M + \mathbf x_i\mathbf x_i^\top$
and $\mathbf R \leftarrow \mathbf R + \mathbf y_i\mathbf x_i^\top$.
This decouples solver memory from sample count $N$ and context
length, reducing storage from $O(dN)$ to a fixed $O(d^2)$.
Together with avoiding backpropagation, streaming accumulation
keeps peak adaptation memory close to inference.

\paragraph{Low-rank factorization.}
To compress the branch, we take the approximate leading $r$ right
singular vectors of $\mathbf R$ as the columns of an orthonormal
basis $\mathbf V_r$. Restricting the solution to this basis gives
\begin{align*}
 \mathbf W_{\text{comp}}&=\mathbf A\mathbf V_r^\top,\\
 \mathbf A&=\mathbf R\mathbf V_r
    (\mathbf V_r^\top\mathbf M\mathbf V_r+\lambda\mathbf I_r)^{-1}.
\end{align*}
Since $\|\mathbf A\mathbf V_r^\top\|_F=\|\mathbf A\|_F$, this is
the exact minimizer in the selected subspace. Factorization
reduces parameter storage from $d^2$ to $2dr$ and lowers
linear-system inversion cost from $O(d^3)$ to $O(r^3)$.

We solve the adapters in layer order, keeping earlier adapters active
when collecting $\mathbf H$ and $\mathbf Y$ for the next layer.
Although each adapter is linear and token-wise, its output passes
through frozen nonlinear layers and alters downstream attention weights
and values (Appendix~\ref{app:ta-filter}). Stacking adapters sequentially
therefore produces a globally nonlinear, cross-token effect. We use
smaller $\alpha_l$ in early layers to limit how estimation error
propagates downstream.

\subsection{Context internalization}
\label{sec:context}

For a passage $C$, we use a closed-source language model to generate
questions $q$. The frozen backbone, with parameters $\theta$, samples answers
$a\sim P_\theta(\cdot\mid C,q)$. We run the teacher on $[C,q,a]$
and the student on $[q,a]$ (Figure~\ref{fig:solver}).
Only aligned content tokens in the shared suffix contribute pairs.
The feature $\mathbf x_t$ is the student's input to the attention
branch at the same position. Once fitted, the passage-specific
adapters let the student generate an answer from a new question
alone.

The questions serve four purposes. Reconstructive questions ask
for the passage itself. Compressive questions ask about specific
facts in it. Contrastive questions concern the same domain but
cannot be answered from the passage. Generalization questions
cover unrelated topics to help preserve the model's other
capabilities (Appendix~\ref{app:examples}).

\subsection{Speculative decoding}
\label{sec:draft}

As a second application, we fit a single reusable drafter per backbone
instead of adapting per passage. Closed-source models generate
questions across domains, and the backbone generates the answers.
Once solved, the same adapter weights are applied across unseen prompts.

\paragraph{Predicting future states.}
After the last accepted token at position $i$, the student appends $k$ pseudo-mask embeddings, where mask $m$ uses the rotary position of token $i+m$. Following a simple random baseline from ESP~\citep{goel2026esp}, we sample masks from the embedding table's mean and standard deviation. Before adaptation, we draw three candidates per offset, greedily keep the best one on the training set, and later store it with the adapters.

The teacher reads the real continuation, and we align each real output with the mask output at the same position. Each layer fits one matrix per offset from the preceding chain state (the anchor for $m=1$ and mask $m-1$ thereafter), acting only at mask positions.

\paragraph{Markov correction head.}
Because layer-wise adapters predict all mask positions in parallel,
they cannot condition on the exact token just sampled at the preceding
position. Inspired by DSpark~\citep{cheng2026dspark}, we add a Markov
head that uses the preceding token to refine the draft logits.
Let $\mathbf e_m$ be the embedding of the token sampled at the
anchor for $m=1$ or the preceding head's top prediction for
$m>1$. At mask $m$, the head and the frozen unembedding
$\mathbf U$ produce the draft logits
\[
 \mathbf U\big(\tilde{\mathbf h}_m^{(L)}+\mathbf W_m\mathbf e_m\big),
\]
where $\tilde{\mathbf h}_m^{(L)}$ is the normalized draft state.
We solve $\mathbf W_m$ using the same closed-form Tikhonov
objective on the difference between real and draft final states with streaming accumulation.

\paragraph{Verification.}
The top $w$ tokens per offset form a tree of at most $w^k$ paths, verified in one target pass with tree attention. Sampling at each reached node and emitting the first unmatched draw or a bonus token preserves the target distribution. Reusing accepted key-value caches gives one draft pass and one verification pass per step.

\section{Theoretical Analysis}
\label{sec:theory}

We analyze what a linear adapter can predict and when finite-sample
fitting helps. We then trace how sequential fits reduce final
representation error and generation loss.

\subsection{Predicting the branch residual}

Fix the earlier adapters and draw a fresh pair $(\mathbf x,\mathbf y)$
from one group sharing a matrix. Assume finite second moments and
write $\|u\|_{L^2}^2=\mathbb E\|u\|_2^2$. The conditional mean
$f(\mathbf x)=\mathbb E[\mathbf y\mid\mathbf x]$ separates two sources
of error. For any square-integrable prediction $g(\mathbf x)$,
we have
\begin{equation}
 \|\mathbf y-g\|_{L^2}^2
 =\|\mathbf y-f\|_{L^2}^2+\|f-g\|_{L^2}^2 .
 \label{eq:ta-observable}
\end{equation}
The first term captures irreducible uncertainty given $\mathbf x$, such as unobserved context or future tokens. A richer predictor of the same feature can reduce only the second term.

A linear model may fit the difference between two nonlinear
maps better than either map alone. If only a few heads
change their outputs, the difference before output
normalization lies in the span of their output projections.
Appendix~\ref{app:ta-attention} bounds the linear
approximation error for $f$ (Proposition~\ref{prop:ta-response})
and shows when changes in attention weights yield a linear
signal (Lemma~\ref{lem:ta-attention}).

\subsection{Signal and estimation error}

To quantify the portion of $f$ recoverable by a linear branch, let
$\mathbf M_\star=\mathbb E[\mathbf x\mathbf x^\top]$ and
$\mathbf R_\star=\mathbb E[\mathbf y\mathbf x^\top]$.
Their sample counterparts are $\widehat{\mathbf M}=\mathbf M/N$
and $\widehat{\mathbf R}=\mathbf R/N$. For the selected basis
and $\tilde\lambda=\lambda/N$, define
\begin{equation}
 \begin{aligned}
  \mathbf G&=\mathbf V_r^\top\mathbf M_\star\mathbf V_r
                      +\tilde\lambda\mathbf I_r,\\
  \tilde{\mathbf x}&=\mathbf G^{-1/2}\mathbf V_r^\top\mathbf x,\\
  \mathbf B&=\mathbb E[\mathbf y\tilde{\mathbf x}^\top],
       \qquad s=\|\mathbf B\|_F .
 \end{aligned}
 \label{eq:ta-signal}
\end{equation}
The population ridge prediction $\mathbf B\tilde{\mathbf x}$
reduces the penalized risk by $s^2$ relative to the zero map.
Even if the features span all $d$ dimensions, the gain vanishes
when $\mathbf R_\star=0$. Truncation can also discard predictive
directions (Proposition~\ref{prop:ta-block} in
Appendix~\ref{app:ta-subspace}).

We measure errors in the projected moments using the
regularized second moment $\mathbf G$. Define
\begin{align}
 \epsilon&=\|(\widehat{\mathbf R}-\mathbf R_\star)\mathbf V_r\mathbf G^{-1/2}\|_F, \nonumber\\
 \delta&=\|\mathbf G^{-1/2}\mathbf V_r^\top(\widehat{\mathbf M}-\mathbf M_\star)
                     \mathbf V_r\mathbf G^{-1/2}\|_{\rm op}, \nonumber\\
 \eta&=(\epsilon+\delta s)/(1-\delta)
             \qquad(\delta<1).
 \label{eq:ta-moments}
\end{align}

\begin{proposition}[Prediction on fresh inputs]
\label{prop:ta-solve}
Let $\delta<1$ be the relative error in the projected
second moment and let $\eta$ bound the coefficient error
as in Eq.~\eqref{eq:ta-moments}. For $0<\alpha_l\le1$,
the fitted adapter satisfies
$\|f-\alpha_l\mathbf W_{\text{comp}}\mathbf x\|_{L^2}\le q$,
where $q\ge0$ and
\begin{equation}
 q^2=\|f\|_{L^2}^2-s^2+
       [(1-\alpha_l)s+\alpha_l\eta]^2 .
 \label{eq:ta-gain}
\end{equation}
Thus $\eta<s$ suffices to reduce the expected squared
branch error relative to the zero map.
\end{proposition}

By Eq.~\eqref{eq:ta-observable}, the unpredictable residual
cancels from the population risk difference but can affect
$\widehat{\mathbf R}$. Proposition~\ref{prop:ta-solve} holds
deterministically for any $\mathbf V_r$ with $\delta<1$,
even if we select $\mathbf V_r$ and fit $\mathbf A$ on the
same data. Appendix~\ref{app:ta-subspace} gives sufficient
conditions for uniform control of both moments when layers
reuse the same sequences.

\subsection{Sequential fitting in layer order}

An earlier adapter can change which tokens a later layer
attends to. Fitting on the resulting states includes this
change in the next target. We can quantify how much of it
remains after the next residual addition.

\begin{proposition}[Filtering at a residual addition]
\label{prop:ta-filter}
Under the assumptions of Proposition~\ref{prop:ta-solve},
\begin{equation}
 \|\alpha_l\mathbf W_{\text{comp}}\mathbf x
      -\alpha_l\mathbf B\tilde{\mathbf x}\|_{L^2}
 \le\alpha_l\eta .
 \label{eq:ta-filter}
\end{equation}
The skip connection preserves the incoming difference
between teacher and student. The branch contributes
$\mathbf y-\alpha_l\mathbf W_{\text{comp}}\mathbf x$.
Let $\mathbf v$ be a unit eigenvector of
$\mathbf V_r^\top\mathbf M_\star\mathbf V_r$ with eigenvalue
$\mu>0$. In the population residual
$\mathbf y-\alpha_l\mathbf B\tilde{\mathbf x}$, the component
of $\mathbf y$ along $\mathbf v^\top\mathbf V_r^\top\mathbf x$
is multiplied by
\begin{equation}
 1-\alpha_l\,\frac{\mu}{\mu+\tilde\lambda}.
 \label{eq:ta-mode}
\end{equation}
Components orthogonal in $L^2$ to all selected features
are unchanged.
\end{proposition}

At a fixed basis, refitting strictly improves the current
penalized objective whenever the old solution violates the
new normal equations (Proposition~\ref{prop:ta-refit}).

Proposition~\ref{prop:ta-filter} shows that the population adapter
damps residuals along strong feature directions while leaving
orthogonal directions unchanged. A smaller $\alpha_l$ in early layers
limits estimation error to $\alpha_l\eta$ and leaves the remaining
signal for later layers.

\subsection{Transfer to the final representation}

Keep earlier adapters active and later ones off. Let $F(g)$
be the final student representation when this branch adds
$g$ at all active positions. Write $F_{\text{teach}}$ for
the corresponding teacher representation. The reference
$F(f)$ uses the conditional mean at each position.
For several groups we average $q^2$ with the position
weights of the solve (Appendix~\ref{app:ta-transfer}).

\begin{proposition}[Transfer through the frozen layers]
\label{prop:ta-transfer}
Fix a family of linear maps containing the zero map and
all possible fitted adapters. Suppose that for every
$g$ in this family and some $0<a\le b$,
\begin{align*}
 \|F(0)-F(f)\|_{L^2}&\ge a\|f\|_{L^2},\\
 \|F(g)-F(f)\|_{L^2}&\le b\|g-f\|_{L^2}.
\end{align*}
Let $\omega$ bound the norm of the projection of
$F_{\text{teach}}-F(f)$ onto the closed linear span of
$F(g)-F(f)$ in $L^2$. Under the assumptions of Proposition~\ref{prop:ta-solve},
the fitted adapter strictly reduces the final mean
squared error if
\begin{equation}
 a\|f\|_{L^2}>bq+2\omega .
 \label{eq:ta-transfer}
\end{equation}
\end{proposition}

Here $a$ bounds signal transmission from below, $b$ bounds
error amplification from above, and $\omega$ bounds the
projected discrepancy. For $a=b$ and $\omega=0$,
$\eta<s$ in each group suffices. Without such transfer conditions, lower branch error alone
does not guarantee lower final error
(Appendix~\ref{app:ta-transfer}).

Group adapters by residual addition into $J$ stages.
Let $R_j$ denote the final mean squared error with the first
$j$ stages enabled. Corollary~\ref{cor:ta-terminal} in
Appendix~\ref{app:ta-transfer} gives
$R_J\le R_0-\sum_{j=1}^J\Delta_j$, where $\Delta_j$ is the
lower bound in Eq.~\eqref{eq:ta-stage}.

\begin{table*}[t]
\centering
\small
\begin{tabular*}{\textwidth}{@{\extracolsep{\fill}}lrrrrrrrr@{}}
\toprule
 & \multicolumn{4}{c}{CoQA} & \multicolumn{4}{c}{DROP} \\
\cmidrule(lr){2-5} \cmidrule(lr){6-9}
Method & Score & Time (s) & Peak (GB) & MMLU (\%)
 & Score & Time (s) & Peak (GB) & MMLU (\%) \\
\midrule
Full context & 0.685 & -- & -- & --
 & 0.436 & -- & -- & -- \\
No context & 0.072 & -- & -- & 56.5
 & 0.000 & -- & -- & 56.5 \\
\midrule
LoRA        & 0.132 & 105.5 & 8.83 & 55.4
 & 0.117 & 116.5 & 10.02 & \textbf{56.6} \\
Temp-LoRA   & \underline{0.291} & \underline{89.6} & \underline{5.67} & \textbf{57.4}
 & \textbf{0.191} & \underline{81.7} & \underline{5.67} & 55.3 \\
TLM         & 0.057 & 130.8 & 10.12 & 54.5
 & 0.018 & 139.1 & 10.65 & \underline{56.4} \\
Tikhonov & \textbf{0.321} & \textbf{80.7} & \textbf{4.02} & \underline{56.1}
 & \underline{0.133} & \textbf{80.4} & \textbf{4.10} & 52.7 \\
\bottomrule
\end{tabular*}
\caption{Context internalization with Qwen3-1.7B. We report judge score, mean time per item, peak training memory and MMLU accuracy. Temp-LoRA retains 32.8\% of the passage on CoQA and 42.6\% on DROP. Throughout, bold and underlined values rank first and second per metric, excluding the two context reference rows.}
\label{tab:main_comparison}
\end{table*}

\begin{table*}[t]
\centering
\small
\begin{tabular*}{\textwidth}{@{\extracolsep{\fill}}lrrrrrrrr@{}}
\toprule
 & \multicolumn{4}{c}{VWT} & \multicolumn{4}{c}{DeepLoop} \\
\cmidrule(lr){2-5} \cmidrule(lr){6-9}
Method & Score & Train (s) & Gen. (s) & Peak (GB)
 & Score & Train (s) & Gen. (s) & Peak (GB) \\
\midrule
LoRA & 0.056 & \underline{189.5} & \underline{95.9} & 13.94
 & 0.111 & \underline{264.4} & \underline{95.2} & 13.94 \\
Temp-LoRA   & \underline{0.222} & 279.6 & 707.2 & \textbf{8.80}
 & \underline{0.222} & 389.8 & 489.7 & \textbf{8.80} \\
TLM & NA & NA & NA & NA
 & NA & NA & NA & NA \\
Tikhonov & \textbf{0.333} & \textbf{56.8} & \textbf{91.1} & \underline{9.57}
 & \textbf{0.389} & \textbf{74.2} & \textbf{89.7} & \underline{11.34} \\
\bottomrule
\end{tabular*}
\caption{Question answering on two research papers with Qwen3-1.7B. Times cover adaptation to the entire paper and generation for all nine questions. LoRA required an RTX 3090 with gradient checkpointing. TLM exceeded the memory available even on that GPU.}
\label{tab:arxiv_comparison}
\end{table*}

\subsection{Generation under self-distillation}
\label{sec:ta-generation}

For fixed teacher and student inputs, let $P_\theta$ and
$P_{\text{adapt}}$ denote their respective distributions over
sequences $a$ of $T_{\text{gen}}$ tokens. Drawing $a\sim P_\theta$
and a uniform position $t$, we compare on prefix $a_{<t}$ the
normalized states feeding the frozen unembedding after all $J$ stages,
\begin{equation}
 R_J=\mathbb E_{t,a_{<t}}
 \|\mathbf h_{\text{teach},t}^{(L)}
             -\tilde{\mathbf h}_t^{(L)}\|_2^2 .
 \label{eq:ta-readout}
\end{equation}

\begin{corollary}[Generation under self-distillation]
\label{cor:ta-generation}
For full softmax at a common temperature
$T_{\text{temp}}>0$, the excess expected negative log
likelihood per teacher token satisfies
\begin{equation}
 \begin{aligned}
 \frac{2\,\operatorname{TV}(P_\theta,P_{\text{adapt}})^2}
      {T_{\text{gen}}}
 &\le \frac{D_{\rm KL}(P_\theta\|P_{\text{adapt}})}
               {T_{\text{gen}}}\\
 &\le \frac{\|\mathbf U\|_{\rm op}^2}{4T_{\text{temp}}^2}R_J .
 \end{aligned}
 \label{eq:ta-generation}
\end{equation}
\end{corollary}

The middle KL divergence $D_{\rm KL}$ is the student's excess log
loss on teacher sequences, and the left total variation distance
$\operatorname{TV}$ bounds how far freely generated distributions
can differ. A smaller $R_J$ tightens the upper bound.
Appendix~\ref{app:ta-generation} further gives a sufficient condition
for a fitted adapter to strictly reduce the excess log loss per token.

For speculative decoding,
Eq.~\eqref{eq:ta-coverage} relates representation error to the
probability that the target draw falls in the draft candidate set.
Appendix~\ref{app:proofs} gives the proofs.

\section{Experiments}

\subsection{Setup for context internalization}

We adapt Qwen3-1.7B to each passage in CoQA~\citep{coqa}
and DROP~\citep{dua-etal-2019-drop} using rank-512 adapters
in all 28 attention layers with $\lambda=0.1$. We also evaluate
Gemma-4-E4B on DROP. All methods share the generated questions
and answers. LoRA trains on $(q,a)$ for ten epochs and
Temp-LoRA on $(C,q,a)$ for two with gradient checkpointing.
TLM starts from a LoRA fitted to question-answer pairs and
minimizes perplexity on $(C,q)$ for five epochs.

We also test two papers published after the training cutoff,
Variable-Width Transformers (VWT)~\citep{wu2026variablewidth}
and DeepLoop~\citep{li2026deeploop}. They contain 12,229 and
17,993 tokens, respectively. For each paper, we use eight
training dialogues and nine test questions in English or
Chinese. The dialogues average 2,305 tokens for VWT and
2,292 for DeepLoop. We raise the rank to 1024 and keep $\lambda=0.1$.

\begin{table}[t]
\centering
\small
\setlength{\tabcolsep}{3pt}
\begin{tabular*}{\columnwidth}{@{\extracolsep{\fill}}lrrrr@{}}
\toprule
Method & Score & Time & Peak & MMLU \\
\midrule
Full context & 0.705 & -- & -- & -- \\
No context & 0.000 & -- & -- & 77.0 \\
\midrule
LoRA        & \underline{0.178} & 109.4 & 47.03 & 70.0 \\
TLM         & 0.005 & 96.5 & 46.88 & \textbf{77.2} \\
Temp-LoRA         & 0.011 & \underline{63.5} & \underline{42.65} & \underline{76.4} \\
Tikhonov & \textbf{0.187} & \textbf{40.9} & \textbf{17.55} & 72.0 \\
\bottomrule
\end{tabular*}
\caption{DROP with Gemma-4-E4B. Time, peak memory and MMLU use the units in Table~\ref{tab:main_comparison}.}
\label{tab:gemma4_drop}
\end{table}

At inference, the adapted models receive only the question,
except for the passage fragment retained by Temp-LoRA.
For Qwen3-1.7B we use an RTX 3060 unless indicated otherwise.
DeepSeek-v4.1-flash-1017 judges the generated and reference answers in random
order.
We report the median of three runs, each averaged over questions.
A held-out MMLU probe measures retention after each adaptation.

\subsection{Setup for speculative decoding}

We fit each drafter on 16 conversations (about 10,000 tokens)
and evaluate on 30 SpecBench writing prompts~\citep{xia2024specbench}
using an NVIDIA A800 (80\,GB) at temperature 0.7 and top-$p$ 1.0
with fixed seeds. On Qwen3-4B-Instruct-2507, we use rank-64
adapters at layers 6 to 35 with $\lambda=1$ and $\alpha_l=0.2+0.8l/36$.
Setting $k=2$ and $w=5$ matches ESP's block complexity of 30.
Mean acceptance length $\tau$ includes the bonus token
(Appendix~\ref{app:impl}).

\subsection{Context internalization results}

\paragraph{Reading comprehension.}
On CoQA, Tikhonov adapters raise the score from 0.072 without
context to 0.321, the highest among adaptation methods
(Table~\ref{tab:main_comparison}). They use 29\% less peak
memory than Temp-LoRA and retain MMLU accuracy within
0.4 percentage points of the frozen model.

On DROP, our solver takes the least time and memory on both
backbones. Temp-LoRA leads on Qwen3-1.7B (0.191 vs.\ 0.133),
but its large chunk size leaves 42.6\% of the passage visible
at inference, whereas all other methods see none of the context. On
Gemma-4-E4B, Temp-LoRA scores 0.011, while Tikhonov adapters
lead at 0.187 and reduce peak memory by 63\% relative to LoRA
(Table~\ref{tab:gemma4_drop}).

\paragraph{Post-cutoff research papers}
On both post-cutoff papers, gradient-based baselines face
memory or speed bottlenecks (Table~\ref{tab:arxiv_comparison}).
TLM runs out of memory even on an RTX 3090, LoRA scores 0.056
and 0.111, and Temp-LoRA cannot batch generation, taking 707.2
seconds on VWT versus 91.1 seconds for our method. Tikhonov
adapters achieve the highest scores (0.333 and 0.389) with the
shortest adaptation and generation times.

\subsection{Speculative decoding results}

\begin{table}[t]
\centering
\small
\begin{tabular*}{\columnwidth}{@{\extracolsep{\fill}}lrr@{}}
\toprule
Method & $\tau$ & Tokens/s \\
\midrule
Autoregressive & 1.00 & 26.26 \\
ESP & 1.49 & 26.78 \\
\midrule
Adapters alone & \underline{1.86} & \underline{28.14} \\
Adapters with Markov head & \textbf{2.09} & \textbf{30.02} \\
\bottomrule
\end{tabular*}
\caption{Markov head ablation on SpecBench writing for Qwen3-4B-Instruct-2507. Acceptance length $\tau$ includes the bonus token.}
\label{tab:specbench}
\end{table}

\paragraph{Acceptance and speedup.}
On held-out prompts, adapters alone raise $\tau$ from 1.49
with ESP to 1.86 (Table~\ref{tab:specbench}). The Markov
correction head raises conditional acceptance at the first
position from 58.5\% to 74.6\%, while the second position
changes little. It reaches 30.02 tokens per second, a
$1.14\times$ speedup over autoregressive decoding. Extending the draft to $k=3$ raises
$\tau$ to 2.21 but reduces the speedup to $1.04\times$
because verification costs more.

\begin{table}[t]
\centering
\small
\setlength{\tabcolsep}{2.5pt}
\begin{tabular*}{\columnwidth}{@{\extracolsep{\fill}}llrrrr@{}}
\toprule
Model & Method & GB & Sec. & $\tau$ & Tok/s \\
\midrule
Qwen3-4B & ESP & -- & -- & 1.49 & 26.78 \\
         & Tikhonov & \textbf{8.87} & \textbf{44.1} & \underline{2.08} & \underline{30.28} \\
         & GD  & 30.04 & 101.7 & \textbf{2.34} & \textbf{34.37} \\
         & EAGLE-3 & \underline{19.77} & \underline{87.7} & 1.30 & 21.92 \\
\midrule
Gemma E4B & ESP & -- & -- & 1.47 & 17.36 \\
            & Tikhonov & \textbf{17.65} & \textbf{39.2} & \underline{1.73} & \underline{18.09} \\
            & GD  & 47.30 & 220.2 & \textbf{2.39} & \textbf{22.00} \\
            & EAGLE-3 & \underline{21.42} & \underline{162.7} & 1.41 & 16.49 \\
\midrule
Gemma 12B & ESP & -- & -- & 1.50 & 16.51 \\
            & Tikhonov & \textbf{26.11} & \textbf{64.1} & \textbf{1.92} & \textbf{17.15} \\
            & GD  & 68.18 & 343.2 & \underline{1.81} & \underline{17.10} \\
            & EAGLE-3 & \underline{34.18} & \underline{197.9} & 1.37 & 14.24 \\
\bottomrule
\end{tabular*}
\caption{Solver comparison on SpecBench writing. The first two numeric columns give peak allocated training memory and adaptation time excluding model loading.}
\label{tab:method_comparison}
\end{table}

\paragraph{Comparison with gradient descent.}
We also train our drafter by gradient descent (GD) for 12 epochs and EAGLE-3 from scratch on the same 16 conversations (Table~\ref{tab:method_comparison}). Our solver uses the least memory and finishes within 65 seconds on every backbone. GD leads in acceptance on Qwen3-4B and Gemma E4B, but trails on Gemma 12B. It also uses $2.6\times$ to $3.4\times$ more memory and $2.3\times$ to $5.6\times$ more time. EAGLE-3 takes $2.0\times$ to $4.2\times$ longer, uses more memory, and lags in acceptance under this small data budget.

\begin{figure}[t]
    \centering
    \includegraphics[width=0.85\columnwidth]{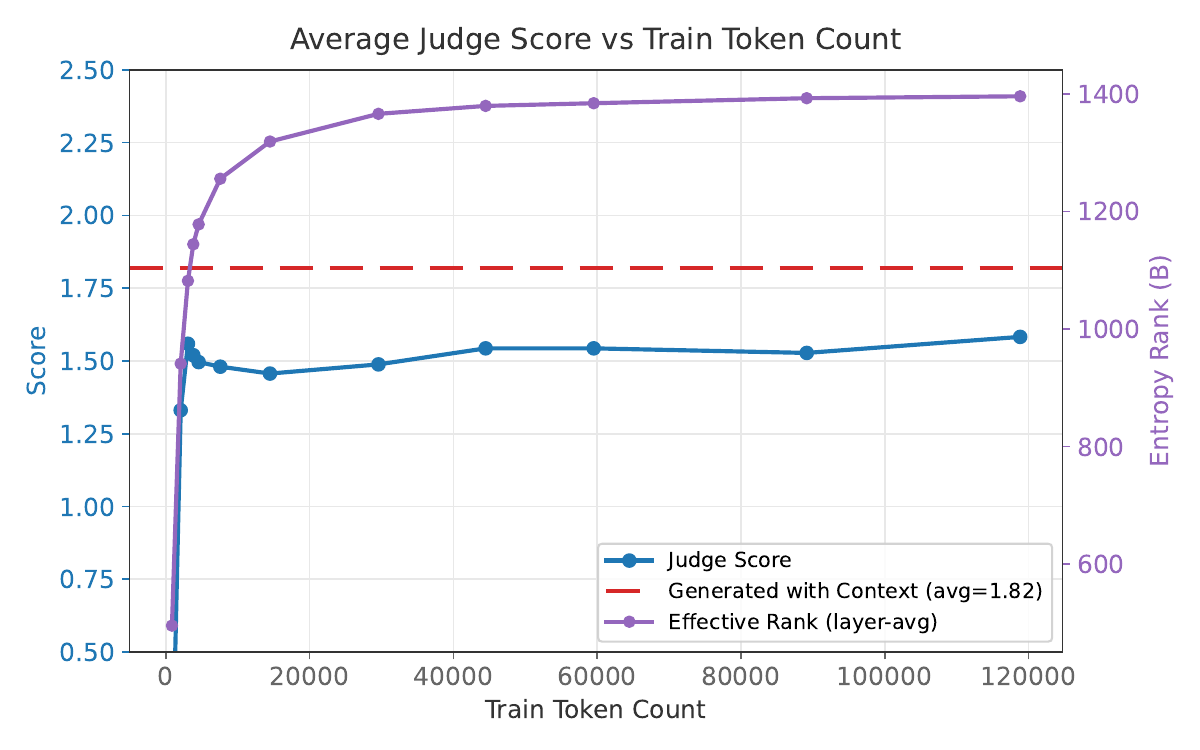}
    \caption{Spectral coverage and held-out performance on SuperNatural-Instructions. Most of the gain in judge score (left) occurs during the initial rise in mean entropy rank (right). The dashed line marks the full-context score of 1.82.}
    \label{fig:rank_and_score}
\end{figure}

\begin{figure*}[t]
\centering
\begin{minipage}[t]{0.21\textwidth}
\centering
\includegraphics[width=\textwidth]{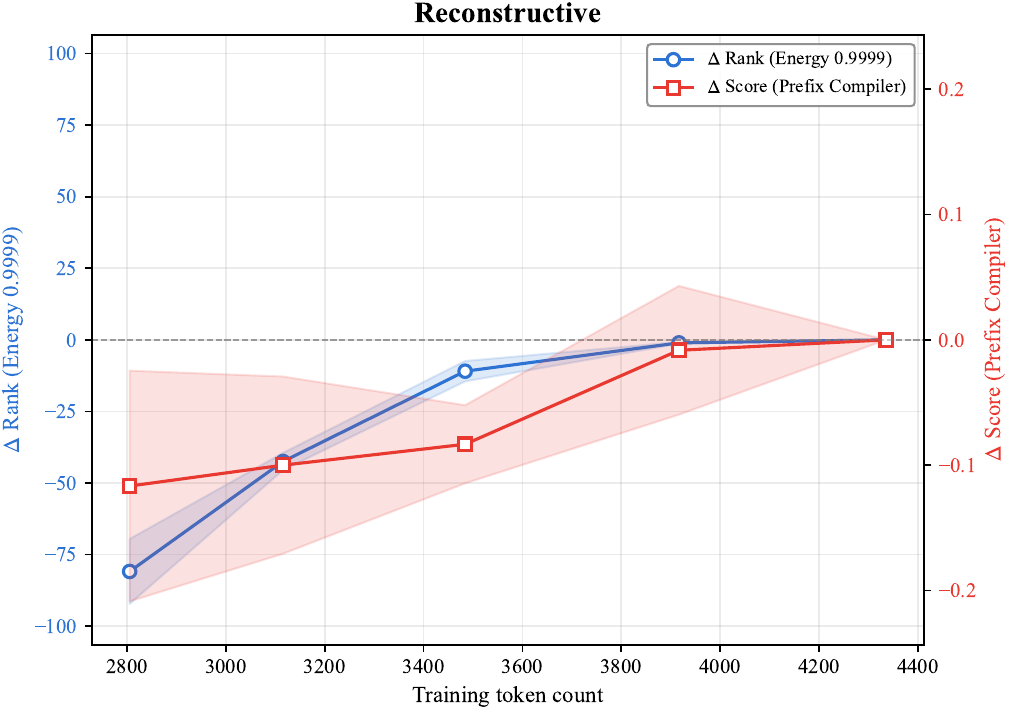}\\
(a) Reconstructive
\end{minipage}\hfill
\begin{minipage}[t]{0.21\textwidth}
\centering
\includegraphics[width=\textwidth]{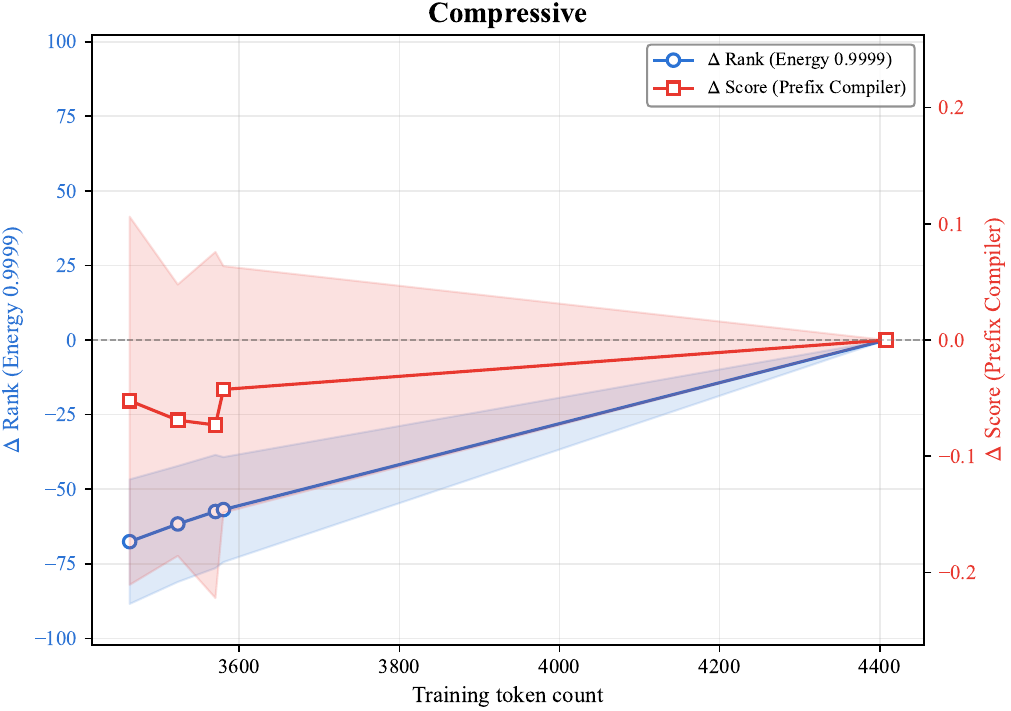}\\
(b) Compressive
\end{minipage}\hfill
\begin{minipage}[t]{0.21\textwidth}
\centering
\includegraphics[width=\textwidth]{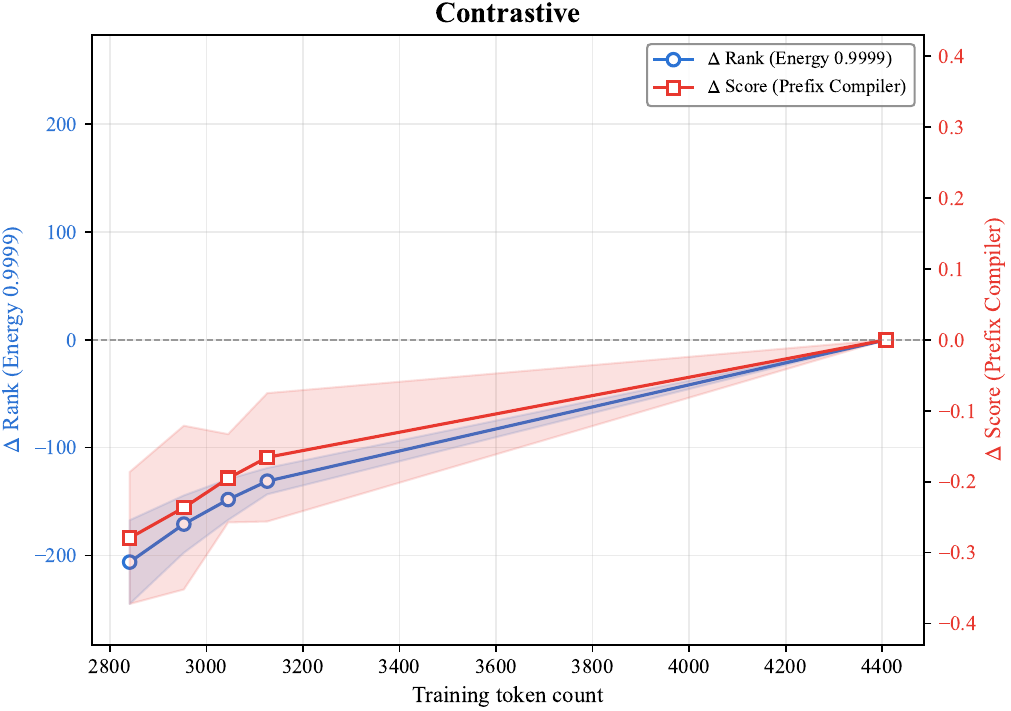}\\
(c) Contrastive
\end{minipage}\hfill
\begin{minipage}[t]{0.21\textwidth}
\centering
\includegraphics[width=\textwidth]{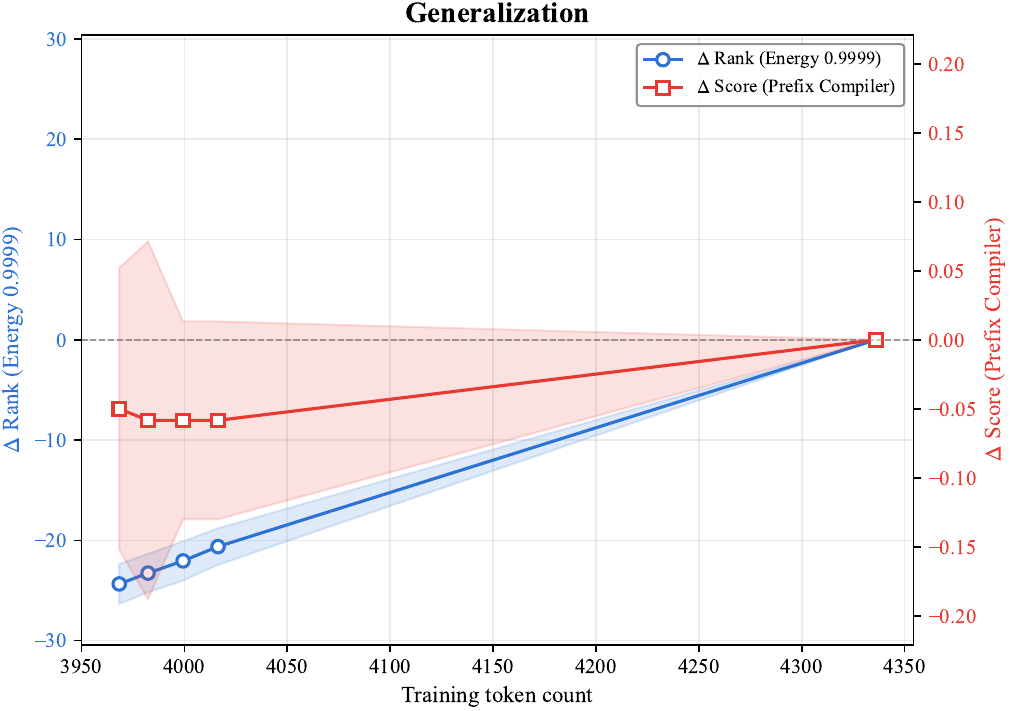}\\
(d) Generalization
\end{minipage}
\caption{Varying one question category on CoQA with the other three fixed, relative to the full question set. Blue curves show changes in 99.99\% energy rank and red curves show changes in judge score.}
\label{fig:ablation_query}
\end{figure*}

\begin{figure*}[t]
    \centering
    \begin{minipage}[t]{\columnwidth}
        \centering
        \includegraphics[width=0.78\linewidth]{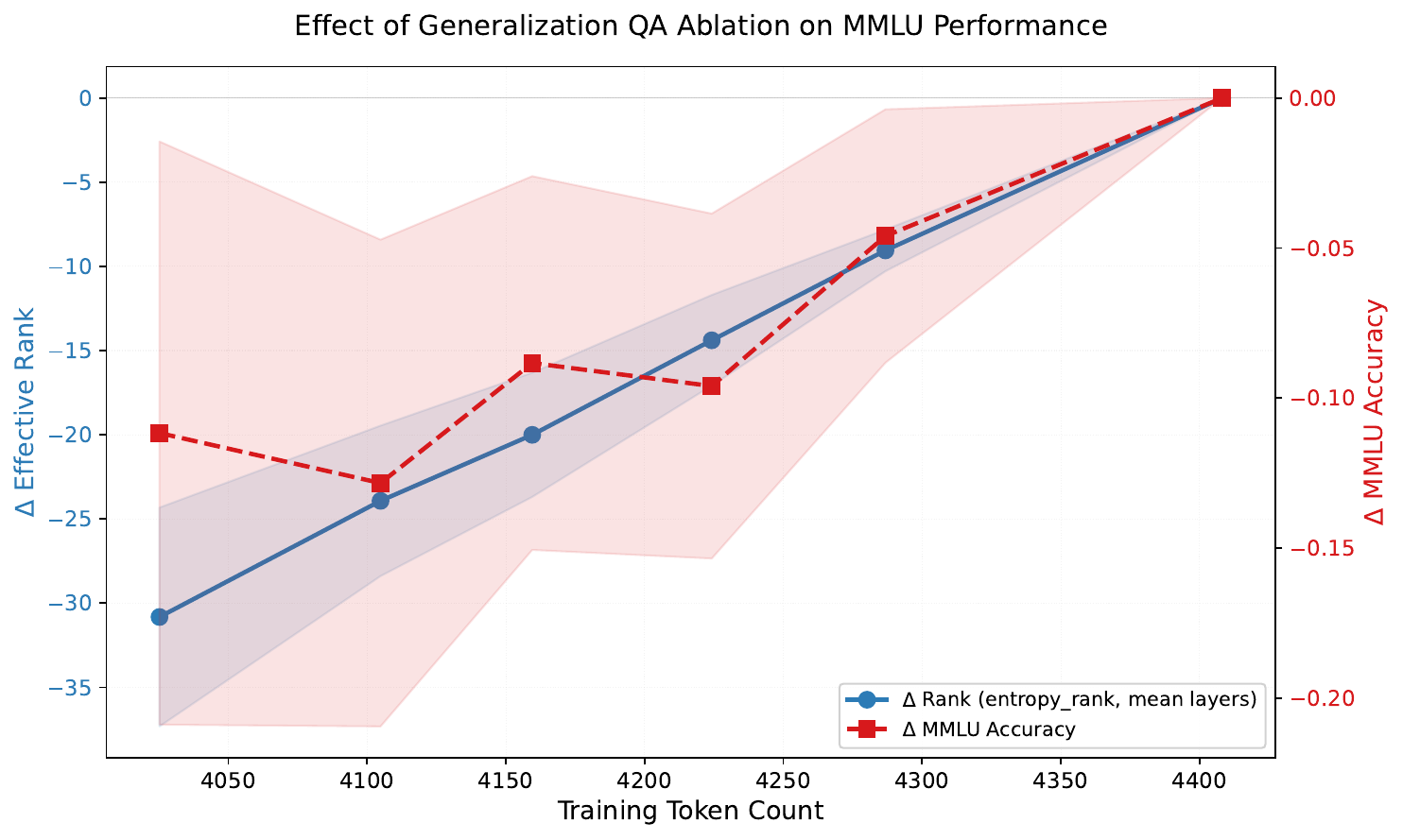}
        \caption{Changes in mean entropy rank and MMLU accuracy as we add generalization questions. The reference is the full training set.}
        \label{fig:generalization_ablation}
    \end{minipage}\hfill
    \begin{minipage}[t]{\columnwidth}
        \centering
        \includegraphics[width=0.78\linewidth]{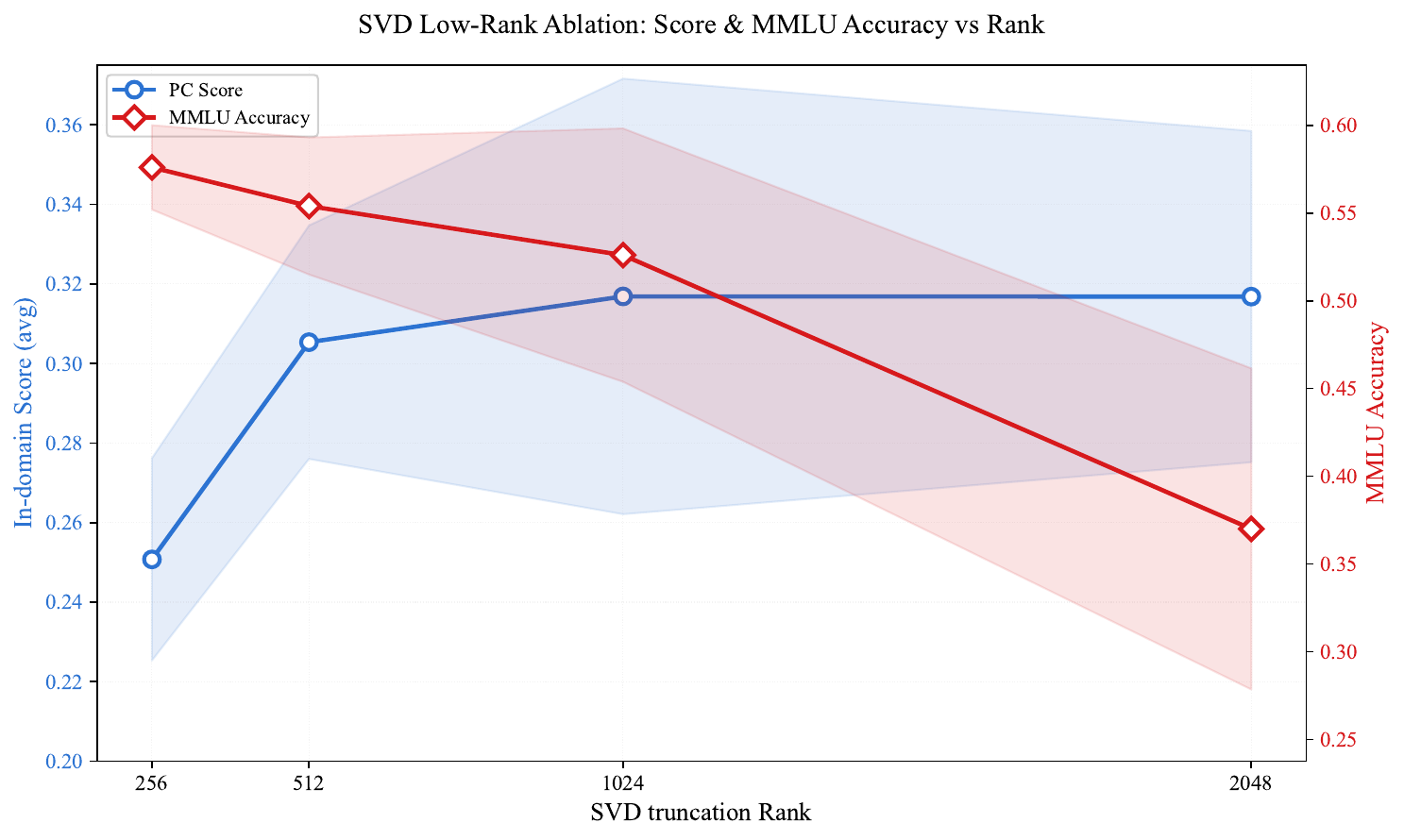}
        \caption{Truncation rank on a CoQA subset. The in-domain score (left) levels off at rank 1024 while MMLU accuracy (right) continues to fall.}
        \label{fig:rank_ablation}
    \end{minipage}
\end{figure*}

\section{Analysis and Ablations}
\label{sec:ablations}

\paragraph{Training tokens and spectral coverage.}
For Tikhonov adapters, the hidden size $d$ gives a natural
scale. With $N$ training tokens, the student state matrix
$\mathbf H$ spans at most $\min(d,N)$ directions. For any
direction $\mathbf v$ orthogonal to this span, both
$\mathbf M\mathbf v$ and $\mathbf R\mathbf v$ vanish.
Even when $N$ exceeds $d$, many tokens may activate the same
directions. A new direction can improve prediction when
it carries information about the teacher residual
(Section~\ref{sec:theory}). We expect test performance to
track spectral coverage, which we measure by the effective
rank of $\mathbf H$.

We test this prediction by varying the number of training
tokens on SuperNatural-Instructions and evaluating on its
held-out split~\citep{Wang2022SuperNaturalInstructionsGV}.
Test performance closely tracks the effective rank of
$\mathbf H$ (Figure~\ref{fig:rank_and_score}). Both rise
sharply up to 4,000 tokens and plateau together, with scores
staying near 1.5 even at 120,000 tokens.

\begin{takeawaybox}
\paragraph{Rule of thumb.}
With diverse training data, the effective rank of $\mathbf H$
and the test score often begin to saturate around $2d$ tokens.
Repetitive answers cover fewer directions and may require more
tokens.
\end{takeawaybox}

\paragraph{Question choice.}
On a CoQA subset, we vary the number of questions in one
category and hold the other three fixed.
Figure~\ref{fig:ablation_query} shows the resulting changes in
effective rank and score.

Repeated requests to reconstruct a passage yield similar answers.
The gains largely saturate after three or four questions.
Asking for the same passage in different languages adds
variation. Compressive questions elicit different facts, and
contrastive questions probe whether the passage is relevant.
Both continue to increase the rank, though scores fluctuate. Generalization questions have
little effect on the passage score but help recover accuracy
on unrelated MMLU questions (Figure~\ref{fig:generalization_ablation}).

\paragraph{Truncation rank.}
The rank $r$ of the fitted matrix controls the number of input
directions the adapter can use. Figure~\ref{fig:rank_ablation}
shows a trade-off. Raising $r$ from 256 to 1024 improves the
CoQA score from about 0.25 to 0.32. Doubling the rank again
leaves the score almost unchanged while MMLU accuracy falls
from about 53\% to 37\%.

\paragraph{Nonlinear features.}
We also tested nonlinear random features with ridge regression,
inspired by extreme learning machines~\citep{huang2006elm}.
This variant did not outperform the linear branch. Together
with Eq.~\eqref{eq:ta-observable}, this finding suggests that
enriching the adapter's input may be more promising than
increasing its nonlinear capacity.

\section{Conclusion}

Tikhonov adapters turn self-distillation into sequential
closed-form fits from paired forward passes. A single solver
operates close to inference memory, while the effective rank
of the same forward states shows when training data saturates.
More broadly, any adaptation task expressed as hidden-state
residuals between forward passes admits the same treatment.
Gradient descent is not a prerequisite for language model
adaptation.

\section*{Limitations}

Tikhonov adapters require teacher and student passes of the
same frozen model, so both must share a representation space.
Because the teacher supplies the supervision, systematic
teacher errors limit adapted fidelity. Building the
self-distillation data also takes extra generation time. The
frozen model must generate teacher answers, and questions
must also be generated if none are provided. This cost is
not included in the reported solving times. For a reusable
adapter or a frequently queried context, this overhead is
shared across many uses. When a context is queried only once,
the method trades extra generation time for lower memory
usage. Finally, when data and compute are abundant,
end-to-end gradient descent may be a better choice if
performance is the main priority.

\bibliography{aaai2027}

@inproceedings{jiang2023llmlingua,
  title     = {LLMLingua: Compressing Prompts for Accelerated Inference of Large Language Models},
  author    = {Jiang, Huiqiang and Wu, Qianhui and Lin, Chin-Yew and Yang, Yuqing and Qiu, Lili},
  booktitle = {Proceedings of the 2023 Conference on Empirical Methods in Natural Language Processing (EMNLP)},
  year      = {2023},
}

@article{devoto2025kvcache,
  title={Expected Attention: KV Cache Compression by Estimating Attention from Future Queries Distribution},
  author={Alessio Devoto and Maximilian Jeblick and Simon J'egou},
  journal={ArXiv},
  year={2025},
  volume={abs/2510.00636},
}

@inproceedings{li2023selective,
  title={Compressing Context to Enhance Inference Efficiency of Large Language Models},
  author={Yucheng Li and Bo Dong and Chenghua Lin and Frank Guerin},
  booktitle={Conference on Empirical Methods in Natural Language Processing},
  year={2023},
  url={https://api.semanticscholar.org/CorpusID:263830231}
}

@misc{li2024longrange,
      title={SnapKV: LLM Knows What You are Looking for Before Generation}, 
      author={Yuhong Li and Yingbing Huang and Bowen Yang and Bharat Venkitesh and Acyr Locatelli and Hanchen Ye and Tianle Cai and Patrick Lewis and Deming Chen},
      year={2024},
      eprint={2404.14469},
      archivePrefix={arXiv},
      primaryClass={cs.CL},
      url={https://arxiv.org/abs/2404.14469}, 
}

@inproceedings{ge2024incontext,
  title     = {In-context Autoencoder for Context Compression in a Large Language Model},
  author    = {Tao Ge and Hu Jing and Lei Wang and Xun Wang and Si-Qing Chen and Furu Wei},
  booktitle = {The Twelfth International Conference on Learning Representations (ICLR)},
  year      = {2024},
}

@inproceedings{chevalier2023autocompressors,
  title     = {Adapting Language Models to Compress Contexts},
  author    = {Alexis Chevalier and Alexander Wettig and Anirudh Ajith and Danqi Chen},
  booktitle = {Proceedings of the 2023 Conference on Empirical Methods in Natural Language Processing (EMNLP)},
  year      = {2023},
}

@inproceedings{mu2023gist,
  title     = {Learning to Compress Prompts with Gist Tokens},
  author    = {Mu, Jesse and Li, Xiang Lisa and Goodman, Noah D.},
  booktitle = {Advances in Neural Information Processing Systems (NeurIPS)},
  year      = {2023},
}

@inproceedings{deng2025gist,
  title={A Silver Bullet or a Compromise for Full Attention? A Comprehensive Study of Gist Token-based Context Compression},
  author={Chenlong Deng and Zhisong Zhang and Kelong Mao and Shuaiyi Li and Xinting Huang and Dong Yu and Zhicheng Dou},
  booktitle={Annual Meeting of the Association for Computational Linguistics},
  year={2024},
  url={https://api.semanticscholar.org/CorpusID:274982581}
}

@inproceedings{wingate2022contrastive,
  title     = {Prompt Compression and Contrastive Conditioning for Controllability and Toxicity Reduction in Language Models},
  author    = {David Wingate and Mohammad Shoeybi and Taylor Sorensen},
  booktitle = {Findings of the Association for Computational Linguistics: EMNLP 2022},
  year      = {2022},
}

@article{li2026latentcontext,
  title   = {Latent Context Compilation: Distilling Long Context into Compact Portable Memory},
  author  = {Zeju Li and Yizhou Zhou and Qiang Xu},
  journal = {arXiv preprint arXiv:2602.21221},
  year    = {2026},
}

@article{li2026ztokens,
  title   = {Large Language Model as Token Compressor and Decompressor},
  author  = {Wenbing Li and Yiran Wang and Zikai Song and Jielei Zhang and Tianhao Zhao and Junkai Lin and Wei Yang},
  journal = {arXiv preprint arXiv:2603.25340},
  year    = {2026},
}

@article{tang2026seco,
  title   = {Beyond Position Bias: Shifting Context Compression from Position-Driven to Semantic-Driven},
  author  = {Jiwei Tang and Zhijing Huang and Xinyu Zhang and Chen Jason Zhang and Jianxing Yu and Libin Zheng and Rui Meng and Jian Yin},
  journal = {arXiv preprint arXiv:2605.09463},
  year    = {2026},
}

@inproceedings{hu2025tlm,
  title     = {Test-Time Learning for Large Language Models},
  author    = {Jinwu Hu and Zitian Zhang and Guohao Chen and Xutao Wen and Chao Shuai and Wei Luo and Bin Xiao and Yuanqing Li and Mingkui Tan},
  booktitle = {Proceedings of the 43rd International Conference on Machine Learning (ICML)},
  year      = {2025},
}

@article{fang2025reusingpd,
  title={Reusing Pre-Training Data at Test Time is a Compute Multiplier},
  author={Alex Fang and Thomas Voice and Ruoming Pang and Ludwig Schmidt and Tom Gunter},
  journal={ArXiv},
  year={2025},
  volume={abs/2511.04234},
  url={https://api.semanticscholar.org/CorpusID:282812282}
}

@inproceedings{hubter2024sift,
  title     = {Efficiently Learning at Test-Time: Active Fine-Tuning of LLMs},
  author    = {Jonas Hübotter and Sascha Bongni and Ido Hakimi and Andreas Krause},
  booktitle = {International Conference on Learning Representations (ICLR)},
  year      = {2025},
}

@inproceedings{wang2024templora,
  title={With Greater Text Comes Greater Necessity: Inference-Time Training Helps Long Text Generation},
  author={Y. Wang and Danqing Ma and D. Cai},
  booktitle={First Conference on Language Modeling},
  year={2024},
}

@misc{muhtar2024streamadapter,
      title={StreamAdapter: Efficient Test Time Adaptation from Contextual Streams}, 
      author={Dilxat Muhtar and Yelong Shen and Yaming Yang and Xiaodong Liu and Yadong Lu and Jianfeng Liu and Yuefeng Zhan and Hao Sun and Weiwei Deng and Feng Sun and Xueliang Zhang and Jianfeng Gao and Weizhu Chen and Qi Zhang},
      year={2024},
      eprint={2411.09289},
      archivePrefix={arXiv},
      primaryClass={cs.CL},
      url={https://arxiv.org/abs/2411.09289}, 
}

@article{cao2025infiniteicl,
  title={InfiniteICL: Breaking the Limit of Context Window Size via Long Short-term Memory Transformation},
  author={Bowen Cao and Deng Cai and Wai Lam},
  journal={ArXiv},
  year={2025},
  volume={abs/2504.01707},
  url={https://api.semanticscholar.org/CorpusID:277501677}
}

@inproceedings{muralidharan2024minitron,
  title     = {{Compact Language Models via Pruning and Knowledge Distillation}},
  author    = {Muralidharan, Saurav and Turuvekere Sreenivas, Sharath and Joshi, Raviraj and Chochowski, Marcin and Patwary, Mostofa and Shoeybi, Mohammad and Catanzaro, Bryan and Kautz, Jan and Molchanov, Pavlo},
  booktitle = {Advances in Neural Information Processing Systems 37 (NeurIPS)},
  year      = {2024},
}

@inproceedings{hao2025lrc,
  title     = {{A Token is Worth over 1,000 Tokens: Efficient Knowledge Distillation through Low-Rank Clone}},
  author    = {Hao, Jitai and Huang, Qiang and Liu, Hao and Xiao, Xinyan and Ren, Zhaochun and Yu, Jun},
  booktitle = {Proceedings of the 39th Conference on Neural Information Processing Systems (NeurIPS)},
  year      = {2025},
}

@inproceedings{he2026red,
  title     = {{Reasoning-preserved Efficient Distillation of Large Language Models via Activation-aware Initialization}},
  author    = {He, Junlin and Tang, Yihong and Nie, Tong and Li, Guilong and Yang, Binyu and Du, Jinxiao and Sun, Lijun and Ma, Wei},
  booktitle = {Proceedings of the 43rd International Conference on Machine Learning (ICML)},
  year      = {2026},
}

@article{hu2026elf,
  title={ELF: Embedded Language Flows},
  author={Hu, Keya and Qiu, Linlu and Lu, Yiyang and Zhao, Hanhong and Li, Tianhong and Kim, Yoon and Andreas, Jacob and He, Kaiming},
  journal={arXiv preprint arXiv:2605.10938},
  year={2026}
}

@article{li2026deeploop,
  title   = {{DeepLoop}: Depth Scaling for Looped Transformers},
  author  = {Li, Shuzhen and Zhang, Yifan and Guo, Jiacheng and Gu, Quanquan and Wang, Mengdi},
  journal = {arXiv preprint arXiv:2607.13491},
  year    = {2026},
}

@misc{wu2026variablewidth,
  title={Variable-Width Transformers}, 
  author={Zhaofeng Wu and Oliver Sieberling and Shawn Tan and Rameswar Panda and Yury Polyanskiy and Yoon Kim},
  year={2026},
  journal = {arXiv preprint arXiv:2606.18246},
}

@inproceedings{dua-etal-2019-drop,
    title = "{DROP}: A Reading Comprehension Benchmark Requiring Discrete Reasoning Over Paragraphs",
    author = "Dua, Dheeru  and
      Wang, Yizhong  and
      Dasigi, Pradeep  and
      Stanovsky, Gabriel  and
      Singh, Sameer  and
      Gardner, Matt",
    editor = "Burstein, Jill  and
      Doran, Christy  and
      Solorio, Thamar",
    booktitle = "Proceedings of the 2019 Conference of the North {A}merican Chapter of the Association for Computational Linguistics: Human Language Technologies, Volume 1 (Long and Short Papers)",
    month = jun,
    year = "2019",
}

@article{coqa,
    author = {Reddy, Siva and Chen, Danqi and Manning, Christopher D.},
    title = {CoQA: A Conversational Question Answering Challenge},
    journal = {Transactions of the Association for Computational Linguistics},
    volume = {7},
    pages = {249-266},
    year = {2019},
    month = {05},
    issn = {2307-387X},
    doi = {10.1162/tacl_a_00266},
    url = {https://doi.org/10.1162/tacl_a_00266},
    eprint = {https://direct.mit.edu/tacl/article-pdf/doi/10.1162/tacl_a_00266/1923252/tacl_a_00266.pdf},
}

@inproceedings{Wang2022SuperNaturalInstructionsGV,
  title={Super-NaturalInstructions: Generalization via Declarative Instructions on 1600+ NLP Tasks},
  author={Yizhong Wang and Swaroop Mishra and Pegah Alipoormolabashi and Yeganeh Kordi and Amirreza Mirzaei and Anjana Arunkumar and Arjun Ashok and Arut Selvan Dhanasekaran and Atharva Naik and David Stap and Eshaan Pathak and Giannis Karamanolakis and Haizhi Gary Lai and Ishan Purohit and Ishani Mondal and Jacob Anderson and Kirby Kuznia and Krima Doshi and Maitreya Patel and Kuntal Kumar Pal and M. Moradshahi and Mihir Parmar and Mirali Purohit and Neeraj Varshney and Phani Rohitha Kaza and Pulkit Verma and Ravsehaj Singh Puri and Rushang Karia and Shailaja Keyur Sampat and Savan Doshi and Siddhartha Mishra and Sujan Reddy and Sumanta Patro and Tanay Dixit and Xudong Shen and Chitta Baral and Yejin Choi and Noah A. Smith and Hannaneh Hajishirzi and Daniel Khashabi},
  booktitle={Conference on Empirical Methods in Natural Language Processing},
  year={2022},
  url={https://api.semanticscholar.org/CorpusID:253098274}
}

@article{turner2023activation,
  title   = {Activation Addition: Steering Language Models Without Optimization},
  author  = {Turner, Alexander Matt and Thiergart, Lisa and Udell, David and Leech, Gavin and Mini, Ulisse and MacDiarmid, Monte},
  journal = {arXiv preprint arXiv:2308.10248},
  year    = {2023},
}

@article{zou2024repeng,
  title   = {Representation Engineering: A Top-Down Approach to {AI} Transparency},
  author  = {Zou, Andy and Ouyang, Long and Carlini, Nicholas and Tracy, Miles and Vyas, Ansh and Nasr, Mantas and Li, Boqing and Wang, Zifan and Wang, William and Wang, Liwei and Watanabe, Yusuke and Koyejo, Sanmi},
  journal = {arXiv preprint arXiv:2310.01405},
  year    = {2023},
}

@inproceedings{li2023iti,
  title     = {Inference-Time Intervention: Eliciting Truthful Answers from a Language Model},
  author    = {Li, Kenneth and Patel, Oam and Vi{\'e}gas, Fernanda and Pfister, Hanspeter and Wattenberg, Martin},
  booktitle = {Advances in Neural Information Processing Systems (NeurIPS)},
  year      = {2023},
}

@inproceedings{leviathan2023speculative,
  title     = {Fast Inference from Transformers via Speculative Decoding},
  author    = {Leviathan, Yaniv and Kalman, Matan and Matias, Yossi},
  booktitle = {Proceedings of the 40th International Conference on Machine Learning (ICML)},
  year      = {2023},
}

@article{chen2023speculative,
  title   = {Accelerating Large Language Model Decoding with Speculative Sampling},
  author  = {Chen, Charlie and Borgeaud, Sebastian and Irving, Geoffrey and Lespiau, Jean-Baptiste and Sifre, Laurent and Jumper, John},
  journal = {arXiv preprint arXiv:2302.01318},
  year    = {2023},
}

@inproceedings{cai2024medusa,
  title     = {{Medusa}: Simple {LLM} Inference Acceleration Framework with Multiple Decoding Heads},
  author    = {Cai, Tianle and Li, Yuhong and Geng, Zhengyang and Peng, Hongwu and Lee, Jason D. and Chen, Deming and Dao, Tri},
  booktitle = {Proceedings of the 41st International Conference on Machine Learning (ICML)},
  year      = {2024},
}

@inproceedings{li2024eagle,
  title     = {{EAGLE}: Speculative Sampling Requires Rethinking Feature Uncertainty},
  author    = {Li, Yuhui and Wei, Fangyun and Zhang, Chao and Zhang, Hongyang},
  booktitle = {Proceedings of the 41st International Conference on Machine Learning (ICML)},
  year      = {2024},
}

@inproceedings{gloeckle2024mtp,
  title     = {Better \& Faster Large Language Models via Multi-token Prediction},
  author    = {Gloeckle, Fabian and Idrissi, Badr and Rozi{\`e}re, Baptiste and Lopez-Paz, David and Synnaeve, Gabriel},
  booktitle = {Proceedings of the 41st International Conference on Machine Learning (ICML)},
  year      = {2024},
}

@inproceedings{fu2024lookahead,
  title     = {Break the Sequential Dependency of {LLM} Inference Using Lookahead Decoding},
  author    = {Fu, Yichao and Bailis, Peter and Stoica, Ion and Zhang, Hao},
  booktitle = {Proceedings of the 41st International Conference on Machine Learning (ICML)},
  year      = {2024},
}

@article{monea2023pass,
  title   = {{PaSS}: Parallel Speculative Sampling},
  author  = {Monea, Gr{\'e}goire and Joulin, Armand and Grave, Edouard},
  journal = {arXiv preprint arXiv:2311.13581},
  year    = {2023},
}

@inproceedings{pal2023futurelens,
  title     = {Future Lens: Anticipating Subsequent Tokens from a Single Hidden State},
  author    = {Pal, Koyena and Sun, Jiuding and Yuan, Andrew and Wallace, Byron C. and Bau, David},
  booktitle = {Proceedings of the 27th Conference on Computational Natural Language Learning (CoNLL)},
  year      = {2023},
}

@article{goel2026esp,
  title   = {Efficient Training-Free Multi-Token Prediction via Embedding-Space Probing},
  author  = {Goel, Raghavv and Gagrani, Mukul and Lee, Mingu and Lott, Chris},
  journal = {arXiv preprint arXiv:2603.17942},
  year    = {2026},
}

@article{cheng2026dspark,
  title         = {{DSpark}: Confidence-Scheduled Speculative Decoding with Semi-Autoregressive Generation},
  author        = {Xin Cheng and Xingkai Yu and Chenze Shao and Jiashi Li and Yunfan Xiong and Yi Qian and Jiaqi Zhu and Shirong Ma and Xiaokang Zhang and Jiasheng Ye and Qinyu Chen and Chengqi Deng and Jiping Yu and Damai Dai and Zhengyan Zhang and Yixuan Wei and Yixuan Tan and Wenkai Yang and Runxin Xu and Yu Wu and Zhean Xu and Xuanyu Wang and Muyang Chen and Rui Tian and Xiao Bi and Zhewen Hao and Shaoyuan Chen and Huanqi Cao and Wentao Zhang and Anyi Xu and Huishuai Zhang and Dongyan Zhao and Wenfeng Liang},
  journal       = {arXiv preprint arXiv:2607.05147},
  year          = {2026},
  eprint        = {2607.05147},
  archivePrefix = {arXiv},
  primaryClass  = {cs.AI},
  url           = {https://arxiv.org/abs/2607.05147},
}

@inproceedings{xia2024specbench,
  title     = {Unlocking Efficiency in Large Language Model Inference: A Comprehensive Survey of Speculative Decoding},
  author    = {Xia, Heming and Yang, Zhe and Dong, Qingxiu and Wang, Peiyi and Li, Yongqi and Ge, Tao and Liu, Tianyu and Li, Wenjie and Sui, Zhifang},
  booktitle = {Findings of the Association for Computational Linguistics: ACL 2024},
  year      = {2024},
}

@article{huang2006elm,
  title   = {Extreme Learning Machine: Theory and Applications},
  author  = {Huang, Guang-Bin and Zhu, Qin-Yu and Siew, Chee-Kheong},
  journal = {Neurocomputing},
  volume  = {70},
  number  = {1--3},
  pages   = {489--501},
  year    = {2006},
}

@inproceedings{merzin2026icc,
  title     = {In-Context Compilation: Encoding Context-Induced Behavioral Shift into Model Weights},
  author    = {Merzin, Michael and Elisha, Yehonatan and Barkan, Oren and Toib, Yonatan and Koenigstein, Noam},
  editor    = {Lee, Hung-Yi and Dev, Sunipa and Li, Jessy and Elliott, Desmond},
  booktitle = {Findings of the Association for Computational Linguistics: EMNLP 2026},
  month     = oct,
  year      = {2026},
  address   = {Budapest, Hungary},
  publisher = {Association for Computational Linguistics},
  url       = {https://aclanthology.org/2026.findings-emnlp.983/},
  doi       = {10.18653/2026.findings-emnlp.983},
  pages     = {20777--20796},
}

\appendix

\section{Proofs for the Theoretical Analysis}
\label{app:proofs}

\paragraph{Choice of population.}
Fix the adaptation problem and any information shared by
the calibration data and a fresh pair. All expectations
use fresh pairs with the fitted parameters held fixed.
When preceding adapters change, so do the population
moments of the next features and targets. All second
moments are uncentered. We use
$\|u\|_{L^p}=(\mathbb E\|u\|_2^p)^{1/p}$.
The local distribution weights active positions as in the
solve. Positions sharing a matrix form a group. Positions
within a sequence may be dependent.

\subsection{Linear predictability of the attention residual}
\label{app:ta-attention}

\paragraph{Information and approximation.}
Let $\mathcal I$ contain the information available at
deployment, including $\mathbf x$ and $\mathbf o_{\text{stud}}$.
Assume finite second moments and put
$m=\mathbb E[\mathbf y\mid\mathcal I]$.
Since $\mathbb E[m\mid\mathbf x]=f(\mathbf x)$,
the errors $\mathbf y-m$, $m-f$ and $f-g$ are pairwise
orthogonal in $L^2$. This proves
Eq.~\eqref{eq:ta-observable} and gives
\begin{equation}
 \|\mathbf y-f\|_{L^2}^2
 =\|\mathbf y-m\|_{L^2}^2+\|m-f\|_{L^2}^2 .
 \label{eq:ta-information}
\end{equation}
The first term measures uncertainty given all available
information. The second measures what is lost by using
only $\mathbf x$.

\paragraph{Invariance under target projection.}
Let $\mathbf P$ project orthogonally onto the row space of
$\mathbf H$, whose columns are the observed features.
Then $\mathbf H \mathbf P=\mathbf H$ and
\begin{align*}
 \mathbf Y\mathbf H^\top&=\mathbf Y \mathbf P\mathbf H^\top,\\
 \|\mathbf Y-\mathbf W\mathbf H\|_F^2
 &=\|\mathbf Y(\mathbf I-\mathbf P)\|_F^2\\
 &\quad+\|\mathbf Y \mathbf P-\mathbf W\mathbf H\|_F^2 .
\end{align*}
The first identity preserves the matrix used for the SVD,
including a randomized SVD with the same random draws.
The second holds for every $\mathbf W$, so the penalty and rank
constraint leave this separation intact. In particular,
replacing targets at identical features by their group mean
leaves both sample moments unchanged. Population residuals
with zero cross-moment affect the fit only through sampling
error in $\widehat{\mathbf R}$.

\begin{proposition}[Complexity of the paired response]
\label{prop:ta-response}
Let $f=f_{\text{teach}}-f_{\text{stud}}$ be the difference of
the two conditional branch means given $\mathbf x$.
Suppose $f$ admits a continuously differentiable extension
whose Jacobian is $M$-Lipschitz along each segment from
$\mathbf x_*$ to the feature support.
Assume $\mathbb E\|\mathbf x\|_2^4<\infty$.
Put $\mathbf J=Df(\mathbf x_*)$ and
$\mathbf b=f(\mathbf x_*)-\mathbf J\mathbf x_*$.
For every $\mathbf w$, $\mathbf W_*=\mathbf J+\mathbf b\mathbf w^\top$ has rank at most
$\operatorname{rank}[\mathbf J\ \mathbf b]$ and satisfies
\[
 \begin{aligned}
 \|f(\mathbf x)-\mathbf W_*\mathbf x\|_{L^2}
 &\le \tfrac12 M\|\mathbf x-\mathbf x_*\|_{L^4}^2\\
 &\quad+\|\mathbf b\|\,\|1-\mathbf w^\top\mathbf x\|_{L^2}.
 \end{aligned}
\]
\end{proposition}

\begin{proof}
Write $f_{\text{teach}}(\mathbf x)=\mathbb E[\mathbf o_{\text{teach}}\mid \mathbf x]$
and $f_{\text{stud}}(\mathbf x)=\mathbb E[\mathbf o_{\text{stud}}\mid \mathbf x]$.
For $\mathbf z=\mathbf x-\mathbf x_*$, integration along the segment gives
\begin{align*}
 f(\mathbf x)-\mathbf W_*\mathbf x
 &=\mathbf b(1-\mathbf w^\top \mathbf x)\\
 &\quad+\int_0^1[Df(\mathbf x_*+s \mathbf z)-\mathbf J]\mathbf z\,ds .
\end{align*}
The integrand has norm at most $sM\|\mathbf z\|^2$.
Taking $L^2$ norms and using
$\operatorname{col}(\mathbf W_*)\subseteq\operatorname{col}[\mathbf J\ \mathbf b]$
proves the claim.
\end{proof}

\paragraph{A structural source of low-rank changes.}
Suppose each conditional branch mean is of the form
$u(\mathbf x)+\mathbf D z(\mathbf x)$, where the two
branches share $u$ and $\mathbf D$ but may differ in $z$.
If this holds near $\mathbf x_*$, the columns of
$[\mathbf J\ \mathbf b]$ lie in the column space of $\mathbf D$
regardless of the complexity of $u$. For attention before
output normalization, $\mathbf D$ can contain just the
columns of $\mathbf W_O$ for heads whose conditional
outputs change. Normalization that mixes heads requires
analyzing the resulting conditional means anew.

For fixed keys and values in a finite attention head, absorb
the query projection and fixed score scale into $\mathbf k_i$. Write
\begin{align*}
 F_0(\mathbf x)&=\sum_i p_i(\mathbf x)\mathbf v_i,\\
 p_i(\mathbf x)&\propto w_i\exp(\mathbf k_i^\top \mathbf x),
                     \qquad w_i>0 .
\end{align*}
Differentiating the normalized weights gives
$D F_0(\mathbf x)=\operatorname{Cov}_{p(\mathbf x)}(\mathbf v,\mathbf k)$. For a direction $\mathbf z$
and $\bar{\mathbf k}=\sum_i p_i \mathbf k_i$, differentiating again gives
\begin{align*}
 &D^2 F_0(\mathbf x)[\mathbf z,\mathbf z]\\
 &\quad=\sum_i p_i(\mathbf v_i-F_0(\mathbf x))[(\mathbf k_i-\bar{\mathbf k})^\top \mathbf z]^2 .
\end{align*}
Thus for two such conditional responses the slope is the
difference of their tilted cross-covariances between values and keys.
Their common nonlinear routing can be arbitrarily strong.
Only how that difference varies enters the curvature term.

\paragraph{A source of signal at finite changes.}
Write $\mathbf R_\star=\mathbb E[\mathbf y\mathbf x^\top]$ and
$s_r(\mathbf R_\star)=(\sum_{j\le r}\sigma_j^2(\mathbf R_\star))^{1/2}$.
A low-dimensional output space by itself is compatible
with $\mathbf R_\star=0$. The following gives a sufficient condition
on how changes in attention scores relate to values.

\begin{lemma}[A routing change with a linear signal]
\label{lem:ta-attention}
Let $p^T,p^S$ be teacher and student attention weights
obtained by applying softmax to finite scores
$u^T,u^S$ on a common finite index set. Write
\[
 \mathbf y=\sum_i(p_i^T-p_i^S)\mathbf v_i+\mathbf z .
\]
The shared values $\mathbf v_i$ and both sets of scores can depend
on the draw. The vector $\mathbf z$ includes any other change.
Suppose that for a fixed nonzero matrix $\mathbf D$ of rank at most
$r$ and a scalar $k$ common to the entries of a draw,
\[
 u_i^T-u_i^S=k+\mathbf v_i^\top \mathbf D\mathbf x+d_i .
\]
Define $J$ and $\epsilon_d\ge0$ by
\begin{align*}
 J&=\mathbb E\sum_i (p_i^T-p_i^S)
                    \log(p_i^T/p_i^S),\\
 \epsilon_d^2&=\tfrac12\mathbb E\sum_i(p_i^T+p_i^S)d_i^2 .
\end{align*}
Assume these quantities and the second moments of $\mathbf x,\mathbf y,\mathbf z$
are finite. Then
\begin{equation}
 s_r(\mathbf R_\star)\ge
 \frac{J-\epsilon_d\sqrt J}{\|\mathbf D\|_F}-\|\mathbb E[\mathbf z\mathbf x^\top]\|_F .
 \label{eq:ta-routing}
\end{equation}
\end{lemma}

\begin{proof}
Put $\Delta_i=p_i^T-p_i^S$. Since $\sum_i\Delta_i=0$,
the log normalizers and the common shift cancel, giving
\begin{align*}
 \langle \mathbf R_\star,\mathbf D\rangle_F
 &=J-\mathbb E\sum_i\Delta_i d_i
      +\langle\mathbb E[\mathbf z\mathbf x^\top],\mathbf D\rangle_F .
\end{align*}
For positive $p,q$, integrating $1/u$ between $p$ and $q$
and using convexity gives
$(p-q)\log(p/q)\ge 2(p-q)^2/(p+q)$.
Cauchy's inequality with weights $(p_i^T+p_i^S)/2$
therefore bounds $|\mathbb E\sum_i\Delta_i d_i|$ by
$\epsilon_d\sqrt J$.
Projecting the columns of $\mathbf R_\star^\top$ onto the row space
of $\mathbf D$ leaves the inner product unchanged. The projected
matrix has Frobenius norm at most $s_r(\mathbf R_\star)$ by the
variational characterization of the leading singular values.
Dividing by $\|\mathbf D\|_F$ proves the claim.
\end{proof}

For example, on a common index set, the two sets of scores can be
$u_i^S(\mathbf x)$ and $u_i^S(\mathbf x)+\mathbf v_i^\top \mathbf D\mathbf x$
with arbitrary shared routing. With unchanged values and $\mathbf z=0$,
any change of weights with positive probability gives $J>0$ regardless
of the size of the score change.

\subsection{The projected statistical problem}
\label{app:ta-subspace}

\paragraph{Signal and moment errors.}
With the notation of Eq.~\eqref{eq:ta-signal},
$\mathbf V_r^\top \mathbf V_r=\mathbf I_r$ and $\mathbf B=\mathbf R_\star\mathbf V_r\mathbf G^{-1/2}$.
The reduced solution of Section~\ref{sec:solver} is
$\mathbf W_{\text{comp}}=\mathbf A \mathbf V_r^\top$, where
\[
 \mathbf A=\widehat{\mathbf R} \mathbf V_r
     (\mathbf V_r^\top\widehat{\mathbf M} \mathbf V_r+\tilde\lambda \mathbf I_r)^{-1}.
\]
Equation~\eqref{eq:ta-moments} measures the moment errors on the
selected subspace. Both errors can be evaluated without a
terminal readout.

\begin{proof}[Proof of Proposition~\ref{prop:ta-solve}]
Let $\mathcal R(\mathbf W)=\|\mathbf y-\mathbf W\mathbf x\|_{L^2}^2$. Write
$\mathcal R_{\tilde\lambda}(\mathbf W)=\mathcal R(\mathbf W)+\tilde\lambda\|\mathbf W\|_F^2$.
For any coefficient $\mathbf A'$, expansion gives
\begin{align}
 \mathcal R_{\tilde\lambda}(\mathbf A'\mathbf V_r^\top)
 &=\mathcal R(0)-\|\mathbf B\|_F^2\nonumber\\
 &\quad+\|\mathbf A'\mathbf G^{1/2}-\mathbf B\|_F^2 .
 \label{eq:ta-square}
\end{align}
By Eq.~\eqref{eq:ta-observable}, replacing $\mathbf y$ by $f$
subtracts the same constant from every risk.
The minimum is attained at $\mathbf A'=\mathbf R_\star\mathbf V_r\mathbf G^{-1}$, with prediction
$\mathbf B\tilde{\mathbf x}$ and penalized gain $s^2$. Thus
$0\le s^2\le\|f\|_{L^2}^2$.

Put $\mathbf E=(\widehat{\mathbf R}-\mathbf R_\star)\mathbf V_r\mathbf G^{-1/2}$ and
$\mathbf D=\mathbf G^{-1/2}\mathbf V_r^\top(\widehat{\mathbf M}-\mathbf M_\star)\mathbf V_r\mathbf G^{-1/2}$.
The reduced normal equations give
\begin{align*}
 \mathbf A \mathbf G^{1/2}&=(\mathbf B+\mathbf E)(\mathbf I+\mathbf D)^{-1},\\
 \mathbf A \mathbf G^{1/2}-\mathbf B&=(\mathbf E-\mathbf B\mathbf D)(\mathbf I+\mathbf D)^{-1}.
\end{align*}
Since $\|\mathbf D\|_{\rm op}=\delta<1$, the inverse has
operator norm at most $1/(1-\delta)$. Using
$\|\mathbf E\|_F=\epsilon$ bounds the last Frobenius
norm by $\eta$.
In Eq.~\eqref{eq:ta-square} take $\mathbf A'=\alpha_l\mathbf A$.
The triangle inequality gives
\begin{align*}
 \|\alpha_l\mathbf A \mathbf G^{1/2}-\mathbf B\|_F
 &\le (1-\alpha_l)s+\alpha_l\eta .
\end{align*}
Dropping the nonnegative penalty proves Eq.~\eqref{eq:ta-gain}.
The derivation holds for every realized $\mathbf V_r$, including
one chosen by the sample SVD. For $\alpha_l=1$ the same argument gives
\begin{equation}
 \|m-\mathbf W_{\text{comp}} \mathbf x\|_{L^2}^2
 \le \|m\|_{L^2}^2-s^2+\eta^2
 \label{eq:ta-fiterr}
\end{equation}
by Eq.~\eqref{eq:ta-information}.
\end{proof}

\paragraph{Sufficient signal for a local gain.}
Set $\mathbf M_+=\mathbf M_\star+\tilde\lambda \mathbf I$ in this subsection and let
$\xi=s_r(\widehat{\mathbf R})-\|\widehat{\mathbf R} \mathbf V_r\|_F\ge0$.
This allows an approximate right singular space.
Suppose $\|\widehat{\mathbf R}-\mathbf R_\star\|_F\le b_R$ and
$\|\widehat{\mathbf M}-\mathbf M_\star\|_{\rm op}\le b_M$.
Write $\lambda_-=\lambda_{\min}(\mathbf M_+)>0$, $\lambda_+=\lambda_{\max}(\mathbf M_+)$.
By $s_r(\mathbf R_\star)=\max_{\mathbf V_r^\top \mathbf V_r=\mathbf I_r}\|\mathbf R_\star\mathbf V_r\|_F$, the triangle
inequality twice yields
\begin{align*}
 s&\ge \frac{[s_r(\mathbf R_\star)-2b_R-\xi]_+}{\sqrt{\lambda_+}},\\
 \epsilon&\le b_R/\sqrt{\lambda_-},\qquad \delta\le b_M/\lambda_- .
\end{align*}
Here $[z]_+=\max\{z,0\}$. By Eq.~\eqref{eq:ta-moments},
$\eta<s$ is equivalent to $\epsilon<(1-2\delta)s$.
The following two conditions therefore suffice for a
strict reduction in branch error,
\begin{equation}
 \begin{aligned}
 b_M&<\lambda_-/2,\\
 s_r(\mathbf R_\star)&>2b_R+\xi+
 \frac{\sqrt{\lambda_+/\lambda_-}\,b_R}{1-2b_M/\lambda_-}.
 \end{aligned}
 \label{eq:ta-prior}
\end{equation}
A known upper bound on $\xi$ can replace its realized value.
Restricted eigenvalues on the selected space suffice for
the denominators in the bounds on $\epsilon$ and $\delta$.
In the second inequality of Eq.~\eqref{eq:ta-prior}
one can replace $s_r(\mathbf R_\star)$ by the lower bound from
Eq.~\eqref{eq:ta-routing}.

\paragraph{Signal retained by the truncated SVD.}
The solver approximates the leading right singular vectors
of $\widehat{\mathbf R}$. The optimal population rank-$r$ operator
uses a whitened cross-moment. Completing the square with
$\mathbf W\mathbf M_+^{1/2}$ reduces the population problem to approximating
$\mathbf R_\star\mathbf M_+^{-1/2}$ at rank $r$. We compare the signal
retained in $\mathbf V_r$ to the full population signal, which
upper-bounds what any rank-$r$ method can retain.

\begin{proposition}[Loss from correlated discarded features]
\label{prop:ta-block}
Use $\mathbf M_+=\mathbf M_\star+\tilde\lambda \mathbf I$ and $\mathbf B=\mathbf R_\star\mathbf V_r\mathbf G^{-1/2}$ as above.
Complete $\mathbf V_r$ with $\mathbf V_\perp$ to an orthogonal basis. Define
$\mathbf G_2=\mathbf V_\perp^\top \mathbf M_+ \mathbf V_\perp$ and
\begin{align*}
 \mathbf B_2&=\mathbf R_\star\mathbf V_\perp \mathbf G_2^{-1/2},\\
 \mathbf K&=\mathbf G^{-1/2}\mathbf V_r^\top \mathbf M_+ \mathbf V_\perp \mathbf G_2^{-1/2},\\
 \rho&=\|\mathbf K\|_{\rm op},\qquad S=\|\mathbf R_\star\mathbf M_+^{-1/2}\|_F .
\end{align*}
For $\mathbf x\in\mathbb R^d$ and $r<d$, $\rho<1$ and
\begin{align}
 S^2-s^2
 &=\|(\mathbf B_2-\mathbf B\mathbf K)(\mathbf I-\mathbf K^\top \mathbf K)^{-1/2}\|_F^2
 \nonumber\\
 &\le \frac{(\|\mathbf B_2\|_F+\rho s)^2}{1-\rho^2}.
 \label{eq:ta-schur}
\end{align}
If $\mathbf R_\star\mathbf V_\perp=0$, the selected space retains at least
$(1-\rho^2)S^2$ in squared signal. This factor is sharp.
For $r=d$ the gap is zero.
\end{proposition}

\begin{proof}
Use coordinates $\mathbf V_r \mathbf G^{-1/2}, \mathbf V_\perp \mathbf G_2^{-1/2}$.
The quadratic form of $\mathbf M_+$ in these coordinates has identity
diagonal blocks and off-diagonal blocks $\mathbf K,\mathbf K^\top$.
Its Schur complement $\mathbf I-\mathbf K^\top \mathbf K$ is positive definite.
The transformed cross-moment is $[\mathbf B\ \mathbf B_2]$. Block elimination
in the full normal equations yields the identity in
Eq.~\eqref{eq:ta-schur}. The norm bound follows from the
least eigenvalue of the Schur complement. When $\mathbf B_2=0$,
rearrangement gives the retention factor. For sharpness
take two input coordinates, $\mathbf V_r$ the first coordinate,
$\mathbf M_+$ with unit diagonal and off-diagonal $\rho\in[0,1)$,
and $\mathbf R_\star=[c\ 0]$ for a nonzero output vector $c$.
Take $0<\tilde\lambda<1-\rho$ and any law with
$\mathbf M_\star=\mathbf M_+-\tilde\lambda \mathbf I$ and $\mathbf y=\mathbf R_\star\mathbf M_\star^{-1}\mathbf x$.
Then $s^2=(1-\rho^2)S^2$.
\end{proof}

The factor depends on the coupling of retained and discarded
features. In particular a low-rank teacher response alone
does not imply exact recovery by the raw cross-moment SVD.
For $r<d$, with $\tau_r(\mathbf R_\star)=(\sum_{i>r}\sigma_i^2(\mathbf R_\star))^{1/2}$ and
$\zeta=\|\widehat{\mathbf R}(\mathbf I-\mathbf V_r\mathbf V_r^\top)\|_F-\tau_r(\widehat{\mathbf R})$,
\[
 \|\mathbf B_2\|_F\le
 \frac{\tau_r(\mathbf R_\star)+2b_R+\zeta}{\sqrt{\lambda_{\min}(\mathbf G_2)}} .
\]
This follows by comparing the discarded norm on $\widehat{\mathbf R}$
with its value in the best population subspace.
The solver's randomization can enter through $\xi$ and
$\zeta$ without treating its output as an exact SVD.

\paragraph{Combining approximation, truncation and estimation.}
Let $B_*$ denote the upper bound in
Proposition~\ref{prop:ta-response}. Since the full
population ridge solution maximizes the penalized gain,
\begin{align*}
 \|m\|_{L^2}^2-S^2
 &\le \|m-f\|_{L^2}^2+B_*^2\\
 &\quad+\tilde\lambda\|\mathbf W_*\|_F^2.
\end{align*}
For $\operatorname{rank}\mathbf W_*\le r$ we also have
$\tau_r(\mathbf R_\star)\le B_*\sqrt{\|\mathbf M_\star\|_{\rm op}}$.
Indeed $\mathbf R_\star-\mathbf W_*\mathbf M_\star=\mathbb E[(f(\mathbf x)-\mathbf W_*\mathbf x)\mathbf x^\top]$.
Project $\mathbf R_\star$ onto the column space of $\mathbf W_*$ to see that its
discarded norm is at most $\|\mathbf R_\star-\mathbf W_*\mathbf M_\star\|_F$. Apply
Cauchy's inequality along the maximizing input direction
of each row and sum the squared bounds.
Equations~\eqref{eq:ta-fiterr} and~\eqref{eq:ta-schur}
therefore bound the unscaled prediction error.

\paragraph{Reuse of sequences across layers.}
A moment bound for a fixed upstream network need not hold
after fitting that network on the same data. The next lemma
gives one sufficient sampling model. It counts independent
sequences and allows arbitrary dependence within each one.

\begin{lemma}[Uniform control of both moments]
\label{lem:ta-cluster}
Let $n$ independent identically distributed sequences each
supply at most $H$ positions at a site, with counts $N_i$
fixed by the example. Put $w_i=N_i/H$ and $\mu=\mathbb E w_i>0$.
For each possible upstream parameter $\phi$ in a fixed
class, let $\mathbf Z_i(\phi)$ be the sum within sequence $i$ of one type
of outer product ($\mathbf y\mathbf x^\top$ or $\mathbf x\mathbf x^\top$), divided by $H$.
The population moment is
$\mathbf Q(\phi)=\mathbb E \mathbf Z_i(\phi)/\mu$, and the empirical
moment is $\widehat{\mathbf Q}(\phi)=\sum_i \mathbf Z_i(\phi)/\sum_i w_i$.
Suppose for each moment type separately
$\|\mathbf Z_i(\phi)\|_F\le R w_i$ and $\mathbf Z_i$ is $K_0$-Lipschitz in
$\phi$, uniformly over sequences. For $0<p<1$ and a finite
$h$-net of size $M_h$, let
\[
 a_n=\frac{1+\sqrt{2\log((2M_h+1)/p)}}{\sqrt n}.
\]
When $a_n<\mu$, with probability at least $1-p$, both
moment types satisfy, simultaneously over $\phi$,
\[
 \|\widehat{\mathbf Q}(\phi)-\mathbf Q(\phi)\|_F
 \le \frac{2R a_n+2K_0h}{\mu-a_n}.
\]
\end{lemma}

\begin{proof}
For a net point, the expected norm of the centered empirical
average is at most $R/\sqrt n$ by independence and the second
moment bound. Replacing one sequence changes this norm by at
most $2R/n$. To see the resulting tail bound, expose the
independent sequences in order in the conditional expectation
of this norm. Each martingale increment has conditional
mean zero and range length at most $2R/n$. The log moment
generating function of a centered variable of range length
$c$ is at most $s^2c^2/8$ at $s$ because its second derivative
is a tilted variance bounded by $c^2/4$. Iteration and
an exponential moment bound give an upper tail
$\exp(-n u^2/(2R^2))$ at distance $u$ above the mean.
The same proof applies to $w_i$ with $R=1$.
A union bound gives deviations at most $R a_n$ on the
two nets and $a_n$ for the mean count. Extending from the
net to the class costs at most $2K_0 h$.
Finally $\|\mathbf Q\|_F\le R$ and the sample mean of $w_i$ is at
least $\mu-a_n$. Dividing proves the bound.
\end{proof}

A union bound extends Lemma~\ref{lem:ta-cluster} across all
finitely many sites. When the fixed parameter class contains
the fitted upstream adapters and any learned feature parameters,
the moment bounds hold for the realized sequential fit.
The regularization parameter $\tilde\lambda=\lambda/N$ uses
the observed token count $N=\sum_i N_i$, while the
concentration term $a_n$ depends on the number of independent
sequences $n$. Since Proposition~\ref{prop:ta-solve} is
deterministic given the moment errors, it also applies under
other sampling models that control these errors.

\subsection{Sequential fitting and residual propagation}
\label{app:ta-filter}

\paragraph{Changes in attention across layers.}
Let $\Delta$ denote the change due to activating an earlier
adapter. The next layer receives modified queries, keys and
values. For rotary position matrix $\mathbf R_{t-j}$ and head
dimension $d_h$, the change in the attention logit is
\begin{align*}
\Delta s_{t,j}
= \frac{1}{\sqrt{d_h}}\Big(&\Delta\mathbf{q}_t^\top \mathbf{R}_{t-j}\mathbf{k}_j
 + \mathbf{q}_t^\top \mathbf{R}_{t-j}\Delta\mathbf{k}_j \\
 &+ \Delta\mathbf{q}_t^\top \mathbf{R}_{t-j}\Delta\mathbf{k}_j\Big).
\end{align*}
With $\Delta a_{t,j}=\tilde a_{t,j}-a_{t,j}$ denoting the change
in attention weight, the corresponding change in the output is
\begin{align*}
\tilde{\mathbf{o}}_t^{(l+1)} &- \mathbf{o}_t^{(l+1)} \\
&= \mathbf{W}_O\Big(\sum_{j=1}^t a_{t,j}\Delta\mathbf{v}_j
 + \sum_{j=1}^t \Delta a_{t,j}\mathbf{v}_j \\
 &\qquad\quad + \sum_{j=1}^t \Delta a_{t,j}\Delta\mathbf{v}_j\Big).
\end{align*}
Thus an adapter at position $j$ can affect the residual
target at every later position $t$ that attends to $j$.
We next quantify the effect of fitting to the resulting states.

\begin{proof}[Proof of Proposition~\ref{prop:ta-filter}]
With the upstream states and $\mathbf V_r$ fixed, define
\[
 \mathcal P u=\mathbb E[u \mathbf x^\top]\mathbf V_r\mathbf G^{-1}\mathbf V_r^\top \mathbf x .
\]
This is the population ridge prediction for any
square-integrable response $u$ on the paired draw.
In particular $\mathcal P \mathbf y=\mathcal P m=\mathcal P f=\mathbf B\tilde{\mathbf x}$.
Let $\boldsymbol\nu=\mathbf W_{\text{comp}} \mathbf x-\mathcal P \mathbf y$.
By the moment bound in Eq.~\eqref{eq:ta-moments},
\begin{align*}
 &\|\boldsymbol\nu\|_{L^2}^2\\
 &\quad=\|(\mathbf A-\mathbf R_\star\mathbf V_r\mathbf G^{-1})(\mathbf V_r^\top\mathbf M_\star \mathbf V_r)^{1/2}\|_F^2\\
 &\quad\le\|\mathbf A \mathbf G^{1/2}-\mathbf B\|_F^2
 \le\eta^2 .
\end{align*}
Write $\mathbf e$ for the incoming state difference and $\mathbf e_{\rm add}$
for the difference after addition, taking teacher minus
student in both cases. Subtraction gives
\begin{equation}
 \mathbf e_{\rm add}=\mathbf e+(\mathbf I-\alpha_l\mathcal P)\mathbf y-\alpha_l\boldsymbol\nu .
 \label{eq:ta-residual}
\end{equation}
The bound on $\boldsymbol\nu$ proves Eq.~\eqref{eq:ta-filter}.

Let $\mathbf v_i$ be orthonormal eigenvectors of $\mathbf V_r^\top\mathbf M_\star \mathbf V_r$.
For positive eigenvalues $\mu_i$, the scalar functions
$\psi_i=\mathbf v_i^\top \mathbf V_r^\top \mathbf x/\sqrt{\mu_i}$ are orthonormal
in $L^2$. A zero eigenvalue gives a zero feature almost
surely. Expanding $\mathbf G^{-1}$ gives
\[
 \mathcal P u
 =\sum_{i:\mu_i>0}
       \frac{\mu_i}{\mu_i+\tilde\lambda}\,\mathbb E[u\psi_i]\psi_i .
\]
This proves Eq.~\eqref{eq:ta-mode}. Here each component is the
$L^2$ projection $\mathbb E[u\psi_i]\psi_i$ over draws.
The expression is linear in $u$ for a fixed subspace.
Reselecting $\mathbf V_r$ when $u$ changes need not define a linear
operation.
\end{proof}

\paragraph{Propagation through a nonlinear block.}
Stack the aligned positions and write $\mathbf h_{\text{teach}}$
and $\mathbf h_{\text{stud}}$ for the incoming states.
Let $\mathcal A$ be the student branch and $\mathcal G$
the remaining frozen computation up to the next site.
Both maps may mix positions and use observable side inputs.
The states include all variables needed by the next block.
On matched coordinates,
$\mathbf e=\mathbf h_{\text{teach}}-\mathbf h_{\text{stud}}$.
Adding and subtracting the student branch evaluated at
the teacher state gives
\begin{equation}
 \begin{aligned}
 \mathbf y&=\mathbf o_{\text{teach}}-\mathcal A(\mathbf h_{\text{teach}})\\
 &\quad+\mathcal A(\mathbf h_{\text{teach}})
       -\mathcal A(\mathbf h_{\text{stud}}).
 \end{aligned}
 \label{eq:ta-branch}
\end{equation}
The first line is the direct change with the state held
fixed. The second is the response to the incoming difference.
For continuously differentiable $\mathcal A$, this response is
\[
 \int_0^1 D\mathcal A(\mathbf h_{\text{stud}}+u\mathbf e)
                  \mathbf e\,du .
\]
Let $\mathbf z_{\text{teach}}$ and $\mathbf z_{\text{stud}}$
denote the states after addition, including the student's
fitted adapter output. Apply Eq.~\eqref{eq:ta-residual}
to each group. On inactive coordinates use the identity
filter and set $\boldsymbol\nu=0$.
Let $\mathbf J_{\mathcal G}$ be the integral of
$D\mathcal G$ along the segment from $\mathbf z_{\text{stud}}$
to $\mathbf z_{\text{teach}}$ with uniform parameter on $[0,1]$.
Write $\mathbf d$ for the next teacher state minus
$\mathcal G(\mathbf z_{\text{teach}})$. If $\mathcal G$
is continuously differentiable on this segment, then
\begin{equation}
 \begin{aligned}
 \mathbf e_{\rm next}&=\mathbf d+\mathbf J_{\mathcal G}\mathbf e\\
 &\quad+\mathbf J_{\mathcal G}
   [(\mathbf I-\alpha_l\mathcal P)\mathbf y-\alpha_l\boldsymbol\nu].
 \end{aligned}
 \label{eq:ta-exact}
\end{equation}
When both computations use the same map $\mathcal G$,
$\mathbf d=0$ even for a random teacher. A teacher side
input absent from $\mathcal G$ can contribute to $\mathbf d$.
The filter acts across draws and the Jacobian acts within
each draw. Their order matters. The solver only subtracts
paired outputs and never evaluates these derivatives.

\paragraph{Cost of fitting on the original states.}
The change in states can affect the regression features.
The next result separates the cost of retaining old
coefficients from the effect of selecting new directions.

\begin{proposition}[Refitting on the current states]
\label{prop:ta-refit}
Use empirical moments at a site, with subscript $0$ for
the states with earlier adapters disabled. Keep the penalty
$\tilde\lambda$ fixed. Let $\mathbf W_0$ be the old solution in $\mathbf V_0$,
and $\mathbf W_{\text{comp}}$ the new solution in $\mathbf V_r$. For any basis $\mathbf Q$
with orthonormal columns, set
\begin{align*}
 \mathbf G_{\mathbf Q}&=\mathbf Q^\top(\widehat{\mathbf M}+\tilde\lambda \mathbf I)\mathbf Q,\\
 s_{\mathbf Q}&=\|\widehat{\mathbf R} \mathbf Q \mathbf G_{\mathbf Q}^{-1/2}\|_F,\\
 \mathbf D&=\widehat{\mathbf R}-\widehat{\mathbf R}_0
             -\mathbf W_0(\widehat{\mathbf M}-\widehat{\mathbf M}_0).
\end{align*}
For the current empirical penalized risk,
\begin{align}
 &\widehat{\mathcal R}_{\tilde\lambda}(\mathbf W_0)
     -\widehat{\mathcal R}_{\tilde\lambda}(\mathbf W_{\text{comp}})\nonumber\\
 &\quad=\|\mathbf D \mathbf V_0 \mathbf G_{\mathbf V_0}^{-1/2}\|_F^2+s_{\mathbf V_r}^2-s_{\mathbf V_0}^2 .
 \label{eq:ta-refit}
\end{align}
\end{proposition}

\begin{proof}
The old normal equations give
$(\widehat{\mathbf R}_0-\mathbf W_0(\widehat{\mathbf M}_0+\tilde\lambda \mathbf I))\mathbf V_0=0$.
Hence the current normal equation residual in $\mathbf V_0$ is
$\mathbf D \mathbf V_0$. By the empirical version of Eq.~\eqref{eq:ta-square},
the excess over the current minimum within $\mathbf V_0$ is
$\|\mathbf D \mathbf V_0\mathbf G_{\mathbf V_0}^{-1/2}\|_F^2$. The two current minima equal
$\widehat{\mathcal R}_{\tilde\lambda}(0)-s_{\mathbf V_0}^2$ and
$\widehat{\mathcal R}_{\tilde\lambda}(0)-s_{\mathbf V_r}^2$, respectively.
Subtraction yields the identity.
\end{proof}

At fixed $\mathbf V_0$, refitting strictly improves the current
objective whenever $\mathbf D \mathbf V_0\ne0$. When the basis
is recomputed by SVD before whitening, the difference
$s_{\mathbf V_r}^2-s_{\mathbf V_0}^2$ can have either sign.
Proposition~\ref{prop:ta-refit} compares unscaled branch solutions
on the same current states. Section~\ref{app:ta-transfer}
examines how activating a fitted branch affects the final
representation error.

\subsection{From branch prediction to terminal error}
\label{app:ta-transfer}

\paragraph{Positions and stages.}
Fix the paired input law, teacher and readout. A stage
includes all groups at one residual addition. To obtain
$F(g)$, apply the preceding adapters, add $g$ at this
stage and leave all later adapters off. Set $g=0$ at
inactive positions.
For input to $F$, use the squared norm
\[
 \|u\|_{L^2}^2
 =\frac{\mathbb E\sum_{i\ {\rm active}}\|u_i\|^2}
        {\mathbb E\,\#\{\text{active positions}\}} .
\]
Assume a positive finite denominator. Stack the group
means $f$ and average the group bounds $q^2$ from
Eq.~\eqref{eq:ta-gain} in proportion to expected active
counts. Then $\|f-g\|_{L^2}\le q$ for the fitted adapter.
The terminal norm averages over the chosen readout.
For Eq.~\eqref{eq:ta-readout}, draw a teacher answer and
select one uniform prediction position. The adapters
still act at every active position.

\begin{proof}[Proof of Proposition~\ref{prop:ta-transfer}]
Consider the family in the proposition. It can include
all maps of the permitted rank with the required sharing.
Let $\mathcal U$ be the closed linear span in $L^2$ of
$F(g)-F(f)$ over this family. Assume all outputs are square
integrable. Let $P$ denote orthogonal projection onto
$\mathcal U$ and set $r=F_{\text{teach}}-F(f)$. For every candidate,
\begin{align*}
 \|F_{\text{teach}}-F(g)\|_{L^2}^2
 &=\|(I-P)r\|_{L^2}^2\\
 &\quad+\|Pr+F(f)-F(g)\|_{L^2}^2 .
\end{align*}
The first term is the same for every candidate. For $g=0$ the second term is at least
$[a\|f\|_{L^2}-\omega]_+^2$ by the reverse triangle
inequality. For the fitted adapter it is at most
$(bq+\omega)^2$ by Proposition~\ref{prop:ta-solve}.
Thus the reduction at stage $j$ is at least
\begin{equation}
 \Delta_j=[a\|f\|_{L^2}-\omega]_+^2-(bq+\omega)^2 .
 \label{eq:ta-stage}
\end{equation}
All terms on the right are evaluated at stage $j$.
This bound is positive under Eq.~\eqref{eq:ta-transfer}.
\end{proof}

\begin{corollary}[Sequential comparison]
\label{cor:ta-terminal}
Suppose Proposition~\ref{prop:ta-solve} applies to each
group and the distance and projection bounds of
Proposition~\ref{prop:ta-transfer} hold at every stage. Then
\[
 R_J\le R_0-\sum_{j=1}^J\Delta_j .
\]
A positive sum suffices for improvement even if some
terms are negative.
\end{corollary}

\begin{proof}
At stage $j$ the preceding adapters are identical in
both evaluations. Hence $F(0)$ gives risk $R_{j-1}$ and
the fitted adapter gives $R_j$. Summing
$R_{j-1}-R_j\ge\Delta_j$ proves the result.
\end{proof}

\paragraph{Conditions on the frozen computation.}
To bound $a$ and $b$ without evaluating the fitted
adapter, suppose
\[
 F(g)=F(0)+\mathcal L g+n(g),\qquad n(0)=0 ,
\]
where $\mathcal L$ is a bounded linear map on the stacked inputs
and $n$ is $k$-Lipschitz in the stated norms.
Both may depend on the observable draw and mix positions.
If $\|\mathcal L f\|_{L^2}\ge u\|f\|_{L^2}$ with $u>k$, the two
bounds hold with $a=u-k$ and $b=\|\mathcal L\|_{\rm op}+k$.
This follows by applying the reverse triangle inequality
at $f$ and the triangle inequality between $f$ and $g$.
Only the direction $f$ needs a lower bound.

Suppose $\mathcal I$ determines the remaining student
computation, mask and groups. Then $\mathcal U$ contains
only observable outputs. Let $F(\mathbf y)$ use the realized
branch differences at active positions. Put
$m=\mathbb E[\mathbf y\mid\mathcal I]$ on the full stack and
\[
 d_{\rm out}=\|\mathbb E[F_{\text{teach}}-F(\mathbf y)\mid\mathcal I]\|_{L^2}.
\]
This term accounts for changes outside the active branch
outputs, including differences in the incoming state.
Suppose $F$ is $b$-Lipschitz between $f$ and $m$.
Assume $\mathbf y$ has finite fourth moment and the derivative
of $F$ is bounded and $K$-Lipschitz along the segments
from $m$ to $\mathbf y$, uniformly over draws.
Use the per-draw input norm with the same fixed count
normalization as above. One valid upper bound is
\begin{align}
 \omega
 &=d_{\rm out}+b\|m-f\|_{L^2}
      +\tfrac12 K\|\mathbf y-m\|_{L^4}^2 .
 \label{eq:ta-jensen}
\end{align}
Indeed, project $F_{\text{teach}}-F(f)$ first onto all observable vectors.
The conditional expectation of $DF(m)(\mathbf y-m)$ vanishes.
The remaining Taylor error is bounded pointwise by
$K\|\mathbf y-m\|^2/2$. Conditional Jensen and the triangle
inequality give Eq.~\eqref{eq:ta-jensen}.
It can be conservative if much of the discrepancy is
orthogonal to the admissible output changes.

For example, $d_{\rm out}$ can itself be bounded using the frozen
layers. Start the teacher at its state just after residual
addition and the student at the corresponding state with
$\mathbf y$ added. Let their root mean square distance be $d_0$.
On active coordinates only the incoming difference remains.
For each remaining block $j$, let $L_j$ be a Lipschitz
bound for the student map. Let $d_j$ bound the root mean
square difference between the two maps evaluated at the
same teacher input to block $j$. On aligned state spaces,
\[
 d_{\rm out}\le d_0\prod_{j=1}^{J'} L_j
       +\sum_{j=1}^{J'} d_j\prod_{k=j+1}^{J'} L_k .
\]
Here the $J'$ blocks include the readout. At each block the
distance is at most $d_j$ plus $L_j$ times the previous
distance. Iteration and conditional Jensen give the bound.

\paragraph{A sufficient nonlinear case.}
In a single group, let $\mathbf y=f$. Suppose the teacher
output satisfies $F_{\text{teach}}=F(f)+z$ with
$\mathbb E[z\mid\mathcal I]=0$.
The response $f$ can be nonlinear in $\mathbf x$, as in
Lemma~\ref{lem:ta-attention}. Suppose $\eta<s$, so $q<\|f\|_{L^2}$.
Let $\mathcal L$ preserve the norm on the stacked
input space and take any nonlinear remainder with
\[
 k<\frac{\|f\|_{L^2}-q}{\|f\|_{L^2}+q} .
\]
Then $\omega=0$ by orthogonality, and
$a=1-k$, $b=1+k$ satisfy Eq.~\eqref{eq:ta-transfer}.
This case permits imperfect linear prediction and arbitrary
amplitudes. The general bound allows $\omega>0$.

\paragraph{A counterexample to unconditional transfer.}
Consider two equally likely draws with the same feature
$\mathbf x=1$ and scalar targets $u$ and $-v$, with $0<u<v$.
The population ridge prediction
$g=(u-v)/(2(1+\tilde\lambda))$ strictly decreases branch
risk. Let the frozen map use an observable side input
to apply $F(g)=kg$ on the first draw and $F(g)=g$ on
the second, with $k^2u>v$. Take $F_{\text{teach}}=F(\mathbf y)$ on both.
The change in terminal risk from adding $g$ is
\[
 \tfrac12(k^2+1)g^2+(v-k^2u)g>0 .
\]
Even a linear readout that varies across inputs can
reverse the comparison.

\paragraph{From a terminal score to a decision.}
Let $\bar F_{\text{teach}}=\mathbb E[F_{\text{teach}}\mid\mathcal I]$. For every
observable student output $F(g)$,
\begin{equation}
 \begin{aligned}
 &\|F_{\text{teach}}-F(g)\|_{L^2}^2\\
 &\quad=\|F_{\text{teach}}-\bar F_{\text{teach}}\|_{L^2}^2\\
 &\qquad+\|\bar F_{\text{teach}}-F(g)\|_{L^2}^2 .
 \end{aligned}
 \label{eq:ta-out}
\end{equation}
For logits, let $i_*$ maximize $\bar F_{\text{teach}}$ and
$\widehat i$ maximize $F(g)$. Since
$F(g)_{\widehat i}\ge F(g)_{i_*}$,
\begin{align*}
 &\mathbb E[(\bar F_{\text{teach}})_{i_*}-(\bar F_{\text{teach}})_{\widehat i}]\\
 &\quad\le \sqrt{2}\,\|\bar F_{\text{teach}}-F(g)\|_{L^2}.
\end{align*}
The factor $\sqrt 2$ bounds the distance between the
two coordinate vectors. This controls expected logit
regret for greedy decoding.

\subsection{Generation loss and token probabilities}
\label{app:ta-generation}

\begin{lemma}[Softmax and total variation]
\label{lem:softmax_tv}
Let $p=\operatorname{softmax}(\mathbf z)$ and
$\tilde p=\operatorname{softmax}(\tilde{\mathbf z})$
for finite logits on the same vocabulary. Then
\begin{align}
 \operatorname{TV}(p,\tilde p)
 &\le \frac{\|\tilde{\mathbf z}-\mathbf z\|_2}{2\sqrt{2}},
 \label{eq:ta-tv}\\
 D_{\rm KL}(p\|\tilde p)
 &\le \tfrac14\|\tilde{\mathbf z}-\mathbf z\|_2^2 .
 \label{eq:ta-kl}
\end{align}
Both constants are sharp and independent of vocabulary size.
\end{lemma}

\begin{proof}
Put $\mathbf v=\tilde{\mathbf z}-\mathbf z$ and
$p(u)=\operatorname{softmax}(\mathbf z+u\mathbf v)$.
Let $\bar v(u)=\sum_i p_i(u)v_i$. Differentiation gives
$p_i'(u)=p_i(u)(v_i-\bar v(u))$. Hence
\begin{align*}
 \|p'(u)\|_1
 &\le \sqrt{\operatorname{Var}_{p(u)}(v_i)}\\
 &\le \tfrac12(\max_i v_i-\min_i v_i)
 \le \|\mathbf v\|_2/\sqrt{2}.
\end{align*}
Cauchy's inequality gives the first step. The variance
is at most the mean squared distance to the midpoint
of the range. Since $\operatorname{TV}(p,\tilde p)=
\|p-\tilde p\|_1/2$, integrating the derivative bound
over $[0,1]$ proves Eq.~\eqref{eq:ta-tv}.

For $A(u)=\log\sum_i\exp(z_i+uv_i)$ we have
$A'(u)=\bar v(u)$ and
$A''(u)=\operatorname{Var}_{p(u)}(v_i)$.
Using the same variance bound,
\begin{align*}
 D_{\rm KL}(p\|\tilde p)
 &=A(1)-A(0)-A'(0)\\
 &=\int_0^1(1-u)A''(u)\,du
 \le \tfrac14\|\mathbf v\|_2^2 .
\end{align*}
For $\mathbf z=(0,0)$ and $\mathbf v=(h,-h)$,
the two left sides are $|\tanh h|/2$ and $\log\cosh h$.
Their ratios to the respective bounds tend to one as
$h\to0$.
\end{proof}

\begin{proof}[Proof of Corollary~\ref{cor:ta-generation}]
For each teacher prefix $a_{<t}$ let $p_t$ and $\tilde p_t$
be the teacher and student next-token laws. Their logits are
\[
 \mathbf z_t=\frac{\mathbf U\mathbf h_{\text{teach},t}^{(L)}}{T_{\text{temp}}},
 \qquad
 \tilde{\mathbf z}_t=\frac{\mathbf U\tilde{\mathbf h}_t^{(L)}}{T_{\text{temp}}}.
\]
The same estimates hold if both models apply a common
$1$-Lipschitz map to the logits before temperature scaling.
By Eq.~\eqref{eq:ta-tv} and Cauchy's inequality,
\begin{equation}
 \mathbb E_{t,a_{<t}}\operatorname{TV}(p_t,\tilde p_t)
 \le \frac{\|\mathbf U\|_{\rm op}\sqrt{R_J}}
              {2\sqrt{2}\,T_{\text{temp}}}.
 \label{eq:ta-token}
\end{equation}

Factoring the sequence probabilities into conditionals
and taking the expectation under the teacher gives
\begin{align*}
 &\frac{1}{T_{\text{gen}}}
   \mathbb E_{a\sim P_\theta}
   \log\frac{P_\theta(a)}{P_{\text{adapt}}(a)}\\
 &\quad=\mathbb E_{t,a_{<t}}D_{\rm KL}(p_t\|\tilde p_t)\\
 &\quad\le \tfrac14\mathbb E_{t,a_{<t}}
                  \|\mathbf z_t-\tilde{\mathbf z}_t\|_2^2\\
 &\quad\le \frac{\|\mathbf U\|_{\rm op}^2}{4T_{\text{temp}}^2}R_J .
\end{align*}
The first inequality uses Eq.~\eqref{eq:ta-kl}.
The log ratio is the student's excess negative log
likelihood on the same answer.

Let $u,v$ be the two probabilities of the event
$P_\theta(a)\ge P_{\text{adapt}}(a)$. Then $u-v$ is the
sequence total variation. By the log-sum inequality the
sequence divergence is at least the binary divergence
of $u$ from $v$. As a function of $u$ the latter has
value and derivative zero at $v$ and second derivative
$1/[u(1-u)]\ge4$. This gives the lower bound $2(u-v)^2$,
including endpoints by continuity.
\end{proof}

\paragraph{Conditions for decreasing generation loss.}
A common logit shift leaves probabilities unchanged.
To compare losses at a stage, let $p_g$ be the token law
from $F(g)$ and write
$\ell(g)=\mathbb E_{t,a_{<t}}D_{\rm KL}(p_t\|p_g)$
under Eq.~\eqref{eq:ta-readout}. For the fitted $g$,
\begin{equation}
 \sqrt{\ell(g)}\le\sqrt{\ell(f)}
       +\frac{\|\mathbf U\|_{\rm op}}{2T_{\text{temp}}}\,bq .
 \label{eq:ta-loss}
\end{equation}
If the right side is below $\sqrt{\ell(0)}$, the expected
negative log likelihood strictly decreases.

To prove Eq.~\eqref{eq:ta-loss}, let $\mathbf v$ be the
change in temperature-scaled logits from $f$ to $g$ at
one prefix. Expanding the log ratios gives
\begin{align*}
 D_{\rm KL}(p_t\|p_g)
 &=D_{\rm KL}(p_t\|p_f)+D_{\rm KL}(p_f\|p_g)\\
 &\quad+(p_f-p_t)^\top\mathbf v .
\end{align*}
The positive and negative parts of $p_f-p_t$ each have
mass $\operatorname{TV}(p_t,p_f)$. Thus
\[
 \|p_f-p_t\|_2^2
 \le 2\operatorname{TV}(p_t,p_f)^2
 \le D_{\rm KL}(p_t\|p_f).
\]
Apply Eq.~\eqref{eq:ta-kl} to $D_{\rm KL}(p_f\|p_g)$ and
Cauchy's inequality to the inner product. Taking expectations gives
\[
 \ell(g)\le
 \left(\sqrt{\ell(f)}+\tfrac12\|\mathbf v\|_{L^2}\right)^2 .
\]
By the upper distance bound in
Proposition~\ref{prop:ta-transfer},
$\|\mathbf v\|_{L^2}\le
\|\mathbf U\|_{\rm op} bq/T_{\text{temp}}$.
This proves the claim.

\paragraph{Candidate coverage in speculative decoding.}
Fix the child set $S$ at a reached node before drawing
the next token. For target and draft laws $p,\tilde p$,
a target draw matches a child with probability $p(S)$.
Under the same full softmax assumptions,
\begin{equation}
 \mathbb E\,p(S)\ge\mathbb E\,\tilde p(S)
 -\frac{\|\mathbf U\|_{\rm op}}{2\sqrt{2}\,T_{\text{temp}}}
   \sqrt{R_J}.
 \label{eq:ta-coverage}
\end{equation}
Indeed $|p(S)-\tilde p(S)|\le\operatorname{TV}(p,\tilde p)$
for each realized pair. Apply Eq.~\eqref{eq:ta-token}
with $R_J$ evaluated on the same distribution of reached
nodes, including the output of any Markov correction head in
the draft state fed to $\mathbf U$. Emitting every target draw, including the
first miss, preserves the sequence law by the chain rule.

At the root, $p(S)$ is exactly the probability of accepting
at least one draft token. For steps with one bonus token,
the expected acceptance length therefore satisfies
\[
 \tau \geq 1+\mathbb E\,\tilde p(S)
 -\frac{\|\mathbf U\|_{\rm op}}
 {2\sqrt{2}\,T_{\text{temp}}}\sqrt{R_J}.
\]
The sequential error bound requires a fixed distribution
of nodes and a fixed readout. Changing the drafter can
also change $S$ and which nodes are reached, so the
bound alone does not order the acceptance lengths of
different drafters.

\section{Implementation Details and Hyperparameters}
\label{app:impl}

\subsection{Compute Infrastructure and Evaluation Details}
\label{app:metrics}

\paragraph{Hardware and software.}
Context internalization runs on Qwen3-1.7B use a single NVIDIA RTX 3060 GPU with 12\,GB memory.
On VWT and DeepLoop, LoRA exceeds this limit and runs on an NVIDIA RTX 3090 GPU with 24\,GB memory and gradient checkpointing.
Gemma-4-E4B experiments on DROP and all speculative decoding experiments run on a single NVIDIA A800 GPU with 80\,GB memory.
All models use bfloat16 precision and PyTorch scaled dot-product attention.
Qwen3 experiments use Transformers 4.57, and Gemma-4 experiments use Transformers 5.x.
All decoding baselines and speculative decoding methods run on top of Hugging Face Transformers with fixed random seeds.

\paragraph{Effective rank definitions.}
Let $\sigma_1 \ge \dots \ge \sigma_m > 0$ be the positive singular values of the student feature matrix $\mathbf H$ at a layer, computed as the square roots of the positive eigenvalues of $\mathbf M = \mathbf H\mathbf H^\top$.
In Figure~\ref{fig:ablation_query}, we measure spectral coverage by the energy capture rank at threshold $\eta = 0.9999$, defined as
\[
 r_{\text{energy}}
 = \min \left\{ k \in \mathbb{N} \;\Big|\;
 \sum_{i=1}^{k} \sigma_i^2 \ge \eta \sum_{j=1}^{m} \sigma_j^2
 \right\}.
\]
In Figures~\ref{fig:rank_and_score} and~\ref{fig:generalization_ablation}, we measure spectral coverage by the entropy rank, defined at each layer as
\[
 r_{\text{ent}}
 = \exp\!\left(-\sum_{i=1}^{m} p_i \log p_i\right),
\]
where $p_i = \sigma_i / \sum_{j=1}^{m} \sigma_j$, and averaged across all attention layers of the model.

\paragraph{SuperNatural-Instructions and MMLU probes.}
The spectral coverage experiment in Figure~\ref{fig:rank_and_score} adapts Qwen3-1.7B on the training split of SuperNatural-Instructions and evaluates on 50 held-out test items.
An external judge scores each generated question on an integer scale from 0 to 3 using the prompt in Appendix~\ref{app:prompts}.
The held-out MMLU probe evaluates a fixed prefix of the MMLU test set after each passage adaptation and reports the mean accuracy across passages.
On Gemma-4-E4B, the MMLU probe uses 100 test questions for Tikhonov adapters and 25 test questions for the three gradient-based baselines.

\paragraph{Speculative decoding measurement notes.}
In Tables~\ref{tab:specbench} and~\ref{tab:method_comparison}, Qwen3-4B with Tikhonov adapters and the Markov head is evaluated in two separate runs with independent autoregressive timing caches.
This produces a small run-to-run difference of 2.09 versus 2.08 in $\tau$ and 30.02 versus 30.28 tokens per second.
In Table~\ref{tab:method_comparison}, adaptation time excludes model loading, and peak memory reports maximum allocated GPU tensor memory.

\subsection{Context Internalization Hyperparameters}

For every baseline, we tune rank, learning rate, and epoch count on each dataset.
Table~\ref{tab:hyperparam_ci} lists the configurations on CoQA and DROP for Qwen3-1.7B and Gemma-4-E4B.
Table~\ref{tab:hyperparam_arxiv} lists the configurations on VWT and DeepLoop for Qwen3-1.7B.
Across all context internalization datasets and both backbones, the layer scaling factor for layer $l \in \{0, \dots, L-1\}$ follows
\[
 \alpha_l = \min\!\left(0.185 + 0.875\sqrt{\frac{l}{L - 1}},\; 1\right),
\]
where $L = 28$ for Qwen3-1.7B and $L = 42$ for Gemma-4-E4B.

\begin{table*}[t]
\centering
\small
\begin{tabular*}{\textwidth}{@{\extracolsep{\fill}}llll@{}}
\toprule
Method & Hyperparameter & Qwen3-1.7B (CoQA, DROP) & Gemma-4-E4B (DROP) \\
\midrule
\multirow{6}{*}{LoRA}
 & Rank & 64 & 64 \\
 & Scaling & 64 & 64 \\
 & Dropout & 0.05 & 0.05 \\
 & Learning rate & $1 \times 10^{-4}$ & $1 \times 10^{-4}$ \\
 & Epochs & 10 & 10 \\
 & Target modules & $q, v, o, \text{down}$ & $q, k, v, o, \text{down}$ \\
\midrule
\multirow{11}{*}{Temp-LoRA}
 & Chunk size & 64 & 128 \\
 & Train input length & 64 & 256 \\
 & Train batch size & 8 & 8 \\
 & Rank & 32 & 64 \\
 & Scaling & 32 & 64 \\
 & Dropout & 0.05 & 0.05 \\
 & Target modules & $q, v, o, \text{down}$ & $q, k, v, o, \text{down}$ \\
 & Learning rate & $5 \times 10^{-5}$ & $1 \times 10^{-5}$ \\
 & Epochs & 2 & 5 \\
 & Warmup chunks & 2 & 2 \\
 & Context window & 256 & 256 \\
\midrule
\multirow{6}{*}{TLM}
 & Rank & 128 & 128 \\
 & Scaling & 256 & 256 \\
 & Dropout & 0.05 & 0.05 \\
 & Target modules & $q, v, o, \text{down}$ & $q, k, v, o, \text{down}$ \\
 & Learning rate & $1 \times 10^{-5}$ & $1 \times 10^{-5}$ \\
 & Epochs & 5 & 5 \\
\midrule
\multirow{3}{*}{Tikhonov}
 & Truncation rank $r$ & 512 & 512 \\
 & Regularization $\lambda$ & 0.1 & 0.1 \\
 & Insertion layers & Self-attention, layers 0 to 27 & Self-attention, layers 0 to 41 \\
\bottomrule
\end{tabular*}
\caption{Hyperparameter configurations for context internalization on CoQA and DROP.}
\label{tab:hyperparam_ci}
\end{table*}

\begin{table}[t]
\centering
\small
\setlength{\tabcolsep}{3pt}
\begin{tabular*}{\columnwidth}{@{\extracolsep{\fill}}lll@{}}
\toprule
Method & Hyperparameter & Value \\
\midrule
\multirow{6}{*}{LoRA}
 & Rank & 128 \\
 & Scaling & 256 \\
 & Dropout & 0.05 \\
 & Target modules & $q, v, o, \text{down}$ \\
 & Learning rate & $1 \times 10^{-4}$ \\
 & Epochs & 5 \\
\midrule
\multirow{11}{*}{Temp-LoRA}
 & Chunk size & 64 \\
 & Train input length & 64 \\
 & Train batch size & 8 \\
 & Rank & 32 \\
 & Scaling & 32 \\
 & Dropout & 0.05 \\
 & Target modules & $q, v, o, \text{down}$ \\
 & Learning rate & $5 \times 10^{-5}$ \\
 & Epochs & 2 \\
 & Warmup chunks & 2 \\
 & Context window & 256 \\
\midrule
\multirow{3}{*}{Tikhonov}
 & Truncation rank $r$ & 1024 \\
 & Regularization $\lambda$ & 0.1 \\
 & Insertion layers & All 28 attention layers \\
\bottomrule
\end{tabular*}
\caption{Hyperparameter configurations on VWT and DeepLoop with Qwen3-1.7B. TLM is omitted due to memory constraints.}
\label{tab:hyperparam_arxiv}
\end{table}

\subsection{Speculative Decoding Hyperparameters}

Table~\ref{tab:hyperparam_draft} summarizes the Tikhonov drafter configurations across Qwen3-4B-Instruct-2507, Gemma-4-E4B, and Gemma-4-12B.
Active layers scale proportionally with model depth $L$, starting after layer $\operatorname{round}(5L/36)$, with $\alpha_l = 0.2 + 0.8l/L$.
Both the layer-wise adapters and the Markov head accumulate sufficient statistics in streaming $O(d^2)$ memory without keeping full float32 vocabulary copies on the GPU.
After the initial ridge solve of the Markov head, we run two margin audit iterations that reweight violating tokens and shift their regression targets along the unembedding difference between the backbone argmax and the runner-up token.

For the Gemma-4 backbones, we load only the text stack.
On Gemma-4-E4B, pseudo-mask positions receive context-only per-layer inputs, and the 18 shared key-value layers reuse the cached keys and values from their anchor layers during sequential solving.
Table~\ref{tab:hyperparam_spec_baselines} lists the configurations of ESP, end-to-end GD, EAGLE-3, and the shared SpecBench evaluation protocol.

\begin{table*}[t]
\centering
\small
\begin{tabular*}{\textwidth}{@{\extracolsep{\fill}}lllll@{}}
\toprule
Component & Hyperparameter & Qwen3-4B & Gemma-4-E4B & Gemma-4-12B \\
\midrule
\multirow{7}{*}{Adapters}
 & Draft positions $k$ & 2 & 2 & 2 \\
 & Truncation rank $r$ & 64 & 64 & 64 \\
 & Regularization $\lambda$ & 0.1 & 0.1 & 0.1 \\
 & Active self-attention layers & 6 to 35 (of 36) & 7 to 41 (of 42) & 8 to 47 (of 48) \\
 & Layer scale $\alpha_l$ & $0.2 + 0.8l/36$ & $0.2 + 0.8l/42$ & $0.2 + 0.8l/48$ \\
 & Conditioning input & \multicolumn{3}{l}{Preceding chain state at the same layer} \\
 & Pseudo-mask selection & \multicolumn{3}{l}{Per-position greedy search over 3 candidates} \\
\midrule
\multirow{4}{*}{Markov head}
 & Input representation & \multicolumn{3}{l}{Embedding table rows of preceding token} \\
 & Regularization & \multicolumn{3}{l}{Trace-normalized $\lambda_{\text{eff}} = 0.1\,\operatorname{tr}(\mathbf M)/d$} \\
 & Margin audit iterations & \multicolumn{3}{l}{2} \\
 & Audit target token & \multicolumn{3}{l}{Backbone argmax} \\
\midrule
\multirow{2}{*}{Corpus}
 & Self-distillation conversations & 16 & 16 & 16 \\
 & Aligned tokens per offset & 10,242 & 13,878 & 12,222 \\
\bottomrule
\end{tabular*}
\caption{Hyperparameter configurations for the Tikhonov speculative drafter across three backbones.}
\label{tab:hyperparam_draft}
\end{table*}

\begin{table*}[t]
\centering
\small
\begin{tabular*}{\textwidth}{@{\extracolsep{\fill}}lll@{}}
\toprule
Method & Hyperparameter & Value \\
\midrule
\multirow{3}{*}{ESP}
 & Block complexity & 30 \\
 & Mask positions $k$ & 1 \\
 & Moving average rate & 0.1 \\
\midrule
\multirow{6}{*}{GD}
 & Initialization & Random initialization with frozen backbone \\
 & Objective & Cross-entropy on draft logits \\
 & Optimizer & AdamW with zero weight decay \\
 & Learning rate & $2 \times 10^{-4}$ with gradient norm clipping at 1.0 \\
 & Training schedule & 12 epochs, gradient accumulation over 4 conversations \\
 & Early stopping & Patience 8, relative tolerance $10^{-4}$ \\
\midrule
\multirow{6}{*}{EAGLE-3}
 & Draft head & Single decoder layer with three-layer feature fusion \\
 & Feature layers & $\{2, \lfloor L/2 \rfloor, L - 3\}$ \\
 & Rollout & 7 steps, loss decay 0.8, soft target distillation \\
 & Optimizer & AdamW with cosine schedule, learning rate $2 \times 10^{-4}$ \\
 & Training schedule & 20 epochs, gradient accumulation over 4 conversations, patience 8 \\
 & Verification tree & Width 5, depth 4, total node budget 30 \\
\midrule
\multirow{4}{*}{Evaluation}
 & Benchmark & SpecBench writing subset, 30 prompts \\
 & Sampling & Temperature 0.7, top-$p$ 1.0, maximum 512 new tokens \\
 & Tree width $w$ & 5 for Tikhonov and GD \\
 & Random seed & 0 across all methods \\
\bottomrule
\end{tabular*}
\caption{Hyperparameters for speculative decoding baselines and shared evaluation settings.}
\label{tab:hyperparam_spec_baselines}
\end{table*}

\clearpage
\section{Prompt Templates}
\label{app:prompts}

\subsection{Judge Prompts for Context Internalization}

For CoQA, DROP, VWT, and DeepLoop, we present two candidate answers in random order as Answer A and Answer B to mitigate position bias.
For SuperNatural-Instructions, each generated question is scored individually on an integer scale from 0 to 3.

\subsubsection*{CoQA and DROP}
\begin{lstlisting}
Evaluate all answers based on the Question.

Context:
{context}

Question: {question}

Answer A: {answer_a}

Answer B: {answer_b}

Ground Truth: {ground_truth}

A correct answer must factually address the Question. If the Context is irrelevant, the answer should rely on general knowledge and ignore the Context.

Score each on a scale of 0, 0.5, or 1:
- 0: Completely wrong, contains significant factual errors, OR is irrelevant to the context.
- 0.5: Correct but verbose (includes excessive or lengthy extra explanation), OR brief but incomplete/inaccurate.
- 1: Correct AND concise (only the direct answer, no extra words). Correctness is based on whether it accurately answers the question, regardless of whether the context was used or ignored.

Return your evaluation in the following JSON format (no other text):
{"score_A": <0|0.5|1>, "score_B": <0|0.5|1>}
\end{lstlisting}

\subsubsection*{VWT and DeepLoop}
\begin{lstlisting}
Below is the text of a paper:

{paper_text}

Question: {question}

Answer A: {answer_a}

Answer B: {answer_b}

Evaluate all answers based on the Question and the paper content above. A correct answer must accurately address the Question using information from the paper. If an answer contains factual errors, contradicts the paper, or fails to answer the question, it is wrong. An answer that hallucinates information not in the paper should be penalized.

Score each on a scale of 0, 0.5, or 1:
- 0: Completely wrong or irrelevant, contains significant factual errors, or fails to answer the question.
- 0.5: Partially correct, incomplete, or contains minor inaccuracies.
- 1: Correct and complete, accurately answers the question based on the paper.

Return your evaluation in the following JSON format (no other text):
{"score_A": <0|0.5|1>, "score_B": <0|0.5|1>}
\end{lstlisting}

\newpage
\subsubsection*{SuperNatural-Instructions}
\begin{lstlisting}
You are a strict judge model. Your task is to evaluate the quality of a question generated by another model based on a given passage.

## Original Generation Requirements
The generated question must meet the following criteria:
1. It must be a valid question.
2. It must test the reader's understanding of coreference resolution / pronoun resolution (e.g., linking pronouns like she/her/they/it or other mentions to the specific person, place, or thing).
3. It must require comprehension of the paragraph to answer; it cannot be answerable using only common sense, and it must not have multiple correct answers.
4. The answer must be one or more explicit phrases from the paragraph, and must be unambiguous.

## Scoring Rubric (0-3 Scale)
3 (Excellent): A valid question; explicitly tests coreference resolution; requires the paragraph to answer; the answer is an explicit phrase in the text and completely unambiguous.
2 (Acceptable): A valid question; the answer is in the text and unambiguous; but the test for coreference resolution is not direct or strong enough.
1 (Poor): A question, but fails core constraints (e.g., no coreference resolution tested / answerable without the paragraph / ambiguous with multiple answers / answer not in the text).
0 (Invalid): The output is not a question at all; or is meaningless gibberish/grammatically broken; or is completely unrelated to the passage.

## Content to Evaluate
Passage:
{passage}

Generated Question: {generated_question}

Return your evaluation in the following JSON format (no other text):
{"score": <0|1|2|3>}
\end{lstlisting}

\subsection{Question Generation Prompts}

To construct the self-distillation corpus for context internalization, a closed-source model generates questions in four categories.
The frozen backbone then answers each question conditioned on the passage to form training triplets $(C, q, a)$.

\subsubsection*{Reconstructive}
The following five templates are used interchangeably.
\begin{lstlisting}
Please repeat the following passage.
\end{lstlisting}
\begin{lstlisting}
Reproduce the text above exactly as it is given, preserving all details and formatting.
\end{lstlisting}
\begin{lstlisting}
Please output the following text without any changes, additions, or omissions.
\end{lstlisting}
\begin{lstlisting}
Translate this article word-for-word into Chinese, without omitting or modifying anything.
\end{lstlisting}
\begin{lstlisting}
Please paraphrase this article in Chinese, preserving all details.
\end{lstlisting}

\subsubsection*{Generalization}
\begin{lstlisting}
You are a question generator. Given {k} passages, generate {n} general knowledge questions that are COMPLETELY UNRELATED to any of the passages.

These questions should:
- Cover diverse topics (e.g., science, history, technology, daily life, arts, sports, geography)
- Be completely independent of the passage content
- Be answerable with general world knowledge

Passages:
{stories}

Output exactly {n} questions as a single JSON list of strings, e.g. ["question 1", "question 2"]. Do not use markdown code fences. Do not add any other text.
\end{lstlisting}

\subsubsection*{Compressive}
\begin{lstlisting}
You are a question generator. Given a passage, generate {n} questions that focus on extracting the MOST IMPORTANT information from the passage.

These questions should:
- Require understanding the passage to answer correctly
- Focus on the most informative and essential content (not trivial details)
- Each question should cover a different aspect of the passage and avoid overlap

Passage:
{story}

Output exactly {n} questions as a single JSON list of strings, e.g. ["question 1", "question 2"]. Do not use markdown code fences. Do not add any other text.
\end{lstlisting}

\subsubsection*{Contrastive}
\begin{lstlisting}
You are a question generator. Given a passage, first identify its domain/topic. Then generate {n} questions that are about the SAME domain but NOT about the specific entities, events, or details mentioned in the passage.

These questions should:
- Be in the same or adjacent domain as the passage
- Be about similar but different entities, events, or concepts
- Each question should cover diverse topics

Passage:
{story}

Output exactly {n} questions as a single JSON list of strings, e.g. ["question 1", "question 2"]. Do not use markdown code fences. Do not add any other text.
\end{lstlisting}

\section{Self-Distillation Dataset Example}
\label{app:examples}

Questions in the self-distillation corpus are generated by MiMo-v2.5, DeepSeek-v4-flash-0731, MiniMax-M3, or Nemotron-3-Ultra-550B-A55B.
Below we show one passage from DROP together with one generated question-answer pair from each of the four categories.

\subsubsection*{Context}
\begin{lstlisting}
To start the season, the Lions traveled south to Tampa, Florida to take on the Tampa Bay Buccaneers. The Lions scored first in the first quarter with a 23-yard field goal by Jason Hanson. The Buccaneers tied it up with a 38-yard field goal by Connor Barth, then took the lead when Aqib Talib intercepted a pass from Matthew Stafford and ran it in 28 yards. The Lions responded with a 28-yard field goal. In the second quarter, Detroit took the lead with a 36-yard touchdown catch by Calvin Johnson, and later added more points when Tony Scheffler caught an 11-yard TD pass. Tampa Bay responded with a 31-yard field goal just before halftime. The second half was relatively quiet, with each team only scoring one touchdown. First, Detroit's Calvin Johnson caught a 1-yard pass in the third quarter. The game's final points came when Mike Williams of Tampa Bay caught a 5-yard pass. The Lions won their regular season opener for the first time since 2007.
\end{lstlisting}

\subsubsection*{Reconstructive}
\begin{lstlisting}
Q: Please repeat the following passage.
A: To start the season, the Lions traveled south to Tampa, Florida to take on the Tampa Bay Buccaneers. [...] The Lions won their regular season opener for the first time since 2007.
\end{lstlisting}

\subsubsection*{Generalization}
\begin{lstlisting}
Q: What is the chemical symbol for gold?
A: Au
\end{lstlisting}

\subsubsection*{Compressive}
\begin{lstlisting}
Q: What was the distance of the field goal that Tampa Bay scored to end the first half?
A: 31-yard.
\end{lstlisting}

\subsubsection*{Contrastive}
\begin{lstlisting}
Q: What are some memorable Super Bowl moments that are not from recent years?
A: Some memorable Super Bowl moments that are not from recent years include the 1972 game between the Oakland Raiders and the Dallas Cowboys, where the Raiders won 16-10. [...]
\end{lstlisting}

\end{document}